\documentclass[10pt]{article}
\usepackage{template/arxiv_preprint}

\usepackage[numbers,sort&compress]{natbib}
\usepackage{booktabs}
\usepackage{amsmath,amssymb}
\usepackage{graphicx}
\usepackage[table]{xcolor}
\usepackage{multirow}
\usepackage{url}
\usepackage[hidelinks]{hyperref}

\definecolor{HeaderBg}{RGB}{232,230,248}
\definecolor{OursBg}{RGB}{255,240,224}
\definecolor{DeltaBg}{RGB}{255,248,240}
\definecolor{GainRed}{RGB}{200,25,25}
\definecolor{DropGreen}{RGB}{20,135,55}

\newcommand{\gain}[1]{\textcolor{GainRed}{\textbf{#1}}}
\newcommand{\drop}[1]{\textcolor{DropGreen}{#1}}

\newcommand{\method}{SafeRoute-MoE}
\newcommand{\bench}{SHOT}

\newcommand{\EtwoQwenTierSStdMoEColMean}{61.81}

\newcommand{\EtwoQwenTierSMoDColMean}{20.30}

\newcommand{\EtwoQwenTierSSafeRouteColMean}{17.44}

\newcommand{\EtwoQwenTierSSafeRouteAucMean}{0.944}

\newcommand{\EtwoQwenTierMMoDColMean}{15.96}

\newcommand{\EtwoQwenTierMSpatMoEAdeMean}{4.93}

\newcommand{\EtwoQwenTierMSafeRouteColMean}{17.13}

\newcommand{\EtwoQwenTierMSafeRouteAdeMean}{4.85}

\newcommand{\EtwoQwenTierLSafeRouteColMean}{14.03}

\newcommand{\EtwoQwenTierXLMoSEColMean}{30.07}

\newcommand{\EtwoQwenTierXLSpatMoEColMean}{29.85}

\newcommand{\EtwoQwenTierXLSafeRouteColMean}{32.17}

\newcommand{\EtwoQwenTierXLSafeRouteAucMean}{0.930}

\newcommand{\EtwoAutoVLATierMReflexVLAColMean}{76.01}

\newcommand{\EtwoAutoVLATierMSafeRouteColMean}{68.45}

\newcommand{\EtwoImpromptuTierMMoDAucMean}{0.841}

\newcommand{\EtwoImpromptuTierMReflexVLAColMean}{47.13}

\newcommand{\EtwoImpromptuTierMSafeRouteColMean}{51.30}

\newcommand{\EtwoImpromptuTierMSafeRouteAucMean}{0.873}

\newcommand{\EtwoImpromptuTierLMoDColMean}{52.01}

\newcommand{\EtwoImpromptuTierLReflexVLAAucMean}{0.847}

\newcommand{\EtwoImpromptuTierLSafeRouteColMean}{43.20}

\newcommand{\EtwoImpromptuTierLSafeRouteAucMean}{0.887}

\title{SafeRoute-MoE: Safety-Criticality-Aware Deterministic Routing for Real-Time Driving Vision-Language-Action Models}

\author{Zikun Guo$^{1,}$\thanks{Corresponding author: Zikun Guo (gzk798412226@gmail.com).}, Chongchong Song$^{2}$, Minglan Chen$^{1}$, Jinyou Zhai$^{1}$, Rongjin Zou$^{1}$}
\affil{$^{1}$School of Autonomous Driving, Xinwei Institute of Artificial Intelligence, Sanya University, Sanya, Hainan, China \quad $^{2}$Geely Automobile Research Institute (Ningbo) Co., Ltd., China}

\begin{document}

\maketitle

\begin{abstract}
Driving vision-language-action (VLA) models increasingly adopt Mixture-of-Experts (MoE) routing to balance representation capacity and computational cost across diverse driving maneuvers.
However, real-world driving safety depends on rare sudden hazards near physical braking deadlines, where routine cruising logs dominate router training.
Empirical diagnosis on the \bench{} sudden-hazard benchmark shows that semantic MoE routers misroute 77.6\% to 85.3\% of sudden hazards to non-emergency experts across compute tiers.
Even spatially attentive semantic routers misroute 50.2\% to 60.1\% of hazards.
On Tier M, misrouted hazards suffer more than double the collision rate of correctly routed hazards (26.00\% vs.\ 11.79\%).
This paper introduces \method{}, a dual-channel deterministic routing head for real-time driving VLAs across multiple compute budgets.
\method{} decouples a multi-query spatial-attention criticality gate from semantic skill routing and deterministically overrides the skill router to activate an isolated safety expert.
Post-hoc validation temperature scaling further calibrates criticality probabilities in \texttt{float64} precision across shallow and deep backbone exits.
We evaluate \method{} over nine real-time settings (Tiers S through L) across Qwen-Drive, AutoVLA, and Impromptu-VLA.
\method{} ranks first in Col@2\%FB on seven real-time settings and ranks first in hazard-versus-control AUC on 9 of 12 total tier settings.
It lowers collision rates by up to 8.82 percentage points on Impromptu-VLA Tier L and 7.55 percentage points on AutoVLA Tier M.
Out of 72 pairwise comparisons on Col@2\%FB, 48 achieve Holm-corrected significance ($p < 0.05$).
The routing head adds 1.44 to 1.51\,ms latency on routine frames and 0.66\,ms on emergency overrides.
It also preserves normal-driving trajectory accuracy and generalizes under physical occlusion and fog.
\end{abstract}

\begin{IEEEkeywords}
Autonomous driving, vision-language-action models, mixture of experts, safety-critical routing, early exit, calibration.
\end{IEEEkeywords}

\section{Introduction}
\label{sec:intro}

Driving vision-language-action (VLA) models unify scene understanding and trajectory planning inside a single foundation architecture~\cite{qwendrive,autovla,impromptuvla,opendrivevla}.
Recent driving frameworks adopt Mixture-of-Experts (MoE) layers to scale capacity without proportional inference cost~\cite{drivemoe2026,expertad2026}.
These routers dispatch inputs to specialized sub-networks across diverse traffic maneuvers.
However, real-world driving safety is governed by rare sudden hazards near physical braking deadlines~\cite{reflexvla2026,guo2026hide}.
Routine driving logs consist overwhelmingly of steady lane-following and turning trajectories.
Standard semantic MoE routers trained on these imbalanced logs fail to isolate localized emergency cues~\cite{drivemoe2026,fedus2022switch}.

\begin{figure}[htbp]
  \centering
  \includegraphics[width=\linewidth]{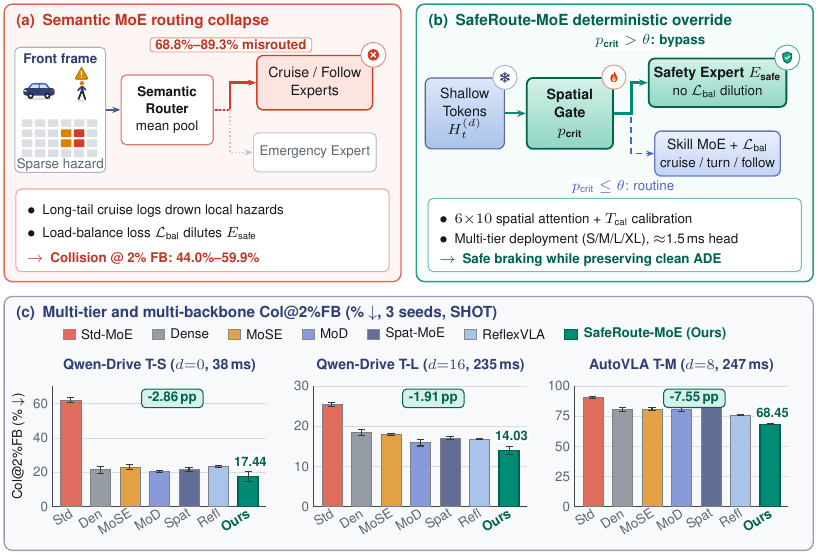}
  \caption{\textbf{Overview of semantic MoE routing collapse and \method{}.}
  \textbf{(a)}~Standard semantic MoE routers pool over routine background tokens and apply load-balancing loss $\mathcal{L}_{\text{bal}}$, misrouting 68.8\%--89.3\% of sudden hazards.
  \textbf{(b)}~\method{} reads shallow backbone tokens $H_t^{(d)}$, estimates criticality $p_{\text{crit}}$ via a spatial gate, and deterministically bypasses the skill router to an unpenalized safety expert $E_{\text{safe}}$.
  \textbf{(c)}~On \bench{}, \method{} achieves the lowest Col@2\%FB across Qwen-Drive T-S (\EtwoQwenTierSSafeRouteColMean\%), Qwen-Drive T-L (\EtwoQwenTierLSafeRouteColMean\%), and AutoVLA T-M (\EtwoAutoVLATierMSafeRouteColMean\%).}
  \label{fig:teaser}
\end{figure}

Empirical diagnosis on the \bench{} sudden-hazard benchmark exposes severe routing collapse across driving MoE heads (Fig.~\ref{fig:teaser}\textbf{a}).
On Qwen-Drive, a semantic Top-1 router (Std-MoE, following DriveMoE~\cite{drivemoe2026}) misroutes 77.6\% to 85.3\% of sudden hazards to non-emergency experts.
This routing failure drives the latency-aware collision rate at a 2\% false-brake budget (Col@2\%FB) to 61.95\% on Tier S.
Even at intermediate Tier M, Std-MoE still suffers a 40.77\% collision rate.
Adding spatial attention to the semantic router (Spat-MoE) reduces misrouting.
Still, 50.2\% to 60.1\% of hazards in Spat-MoE miss the primary safety expert.
On Tier M, misrouted hazards collide at 26.00\% compared to 11.79\% for correctly routed hazards.
Routing accuracy therefore directly controls collision outcomes under tight braking deadlines.

Three structural mechanisms cause this failure.
First, routine driving frames dominate training logs.
Global semantic pooling averages sparse hazard tokens across dozens of background road patches.
The router therefore clusters global road topology rather than localized emergent obstacles.
Second, auxiliary load-balancing losses enforce uniform expert utilization across every expert~\cite{shazeer2017moe,fedus2022switch}.
This penalty pushes rare hazard frames into routine skill experts and dilutes safety specialization.
Third, executing full backbone depth couples hazard detection to late inference completion~\cite{reflexvla2026,streaming}.
Deep-layer logits also suffer from strong overconfidence under \texttt{float32} saturation~\cite{guo2017calibration}.
This saturation destabilizes calibrated false-brake operating points across compute tiers.

In this paper, we address sudden-hazard routing collapse by introducing \method{} (Fig.~\ref{fig:teaser}\textbf{b}).
\method{} is a dual-channel deterministic routing head for real-time driving VLAs across multiple compute tiers.
It separates safety-criticality estimation from semantic driving-skill specialization through three coordinated mechanisms.
First, a shallow multi-query spatial-attention gate inspects visual tokens at a chosen backbone exit depth $d$.
This spatial gate isolates localized hazards from routine background clutter.
A quadratic tail-margin regularizer further suppresses hard-negative false alarms near parked occluders.
Second, a deterministic override bypasses the semantic skill router whenever calibrated criticality $p_{\text{crit}}$ exceeds a threshold $\theta$.
The override activates an isolated safety expert $E_{\text{safe}}$ excluded from load-balancing regularization.
Meanwhile, three load-balanced skill experts preserve routine trajectory accuracy on normal frames.
Third, post-hoc validation temperature scaling in \texttt{float64} precision calibrates criticality probabilities across early, intermediate, and full-depth exits.

We evaluate \method{} against six parameter-matched baselines across Qwen-Drive~\cite{qwendrive}, AutoVLA~\cite{autovla}, and Impromptu-VLA~\cite{impromptuvla}.
Experiments span four compute tiers (S, M, L, and XL).
These tiers correspond to vision-encoder, shallow, mid-depth, and full-depth backbone exits.
Testing across three distinct VLA backbones verifies whether criticality-gated routing transfers across heterogeneous visual token densities and latency regimes.
Over the nine real-time settings across Tiers S through L, \method{} achieves the lowest Col@2\%FB in seven settings (Fig.~\ref{fig:teaser}\textbf{c}).
On Qwen-Drive Tier L, \method{} reaches \EtwoQwenTierLSafeRouteColMean\% Col@2\%FB versus 15.94\% for MoD~\cite{raposo2024mod}.
On AutoVLA Tier M, \method{} lowers Col@2\%FB to \EtwoAutoVLATierMSafeRouteColMean\% versus 76.01\% for ReflexVLA~\cite{reflexvla2026}.
On Impromptu-VLA Tier L, \method{} achieves \EtwoImpromptuTierLSafeRouteColMean\% Col@2\%FB versus 52.01\% for MoD.
Across all 12 backbone-tier configurations, \method{} attains the highest hazard-versus-control AUC in nine settings.
Out of 72 pairwise comparisons on Col@2\%FB, 48 reach Holm-corrected significance ($p < 0.05$).
The routing head adds 1.44 to 1.51\,ms latency on the routine path and 0.66\,ms on emergency overrides.
It also generalizes across 5-fold scene-disjoint cross-validation and HIDE physical occlusion and fog corruptions~\cite{guo2026hide}.

Our main contributions are summarized below.
\begin{itemize}
  \item \textbf{Diagnosis of MoE routing collapse.} We quantify semantic MoE misrouting on sudden hazards across compute tiers. We show that misrouted hazards suffer up to 2.2 times higher collision rates than correctly routed hazards.
  \item \textbf{Dual-channel deterministic routing.} We propose \method{}, pairing a 4-query spatial criticality gate with an unpenalized safety expert override and \texttt{float64} temperature scaling.
  \item \textbf{Multi-tier and multi-backbone evaluation.} We benchmark seven parameter-matched heads across three VLA backbones and four compute tiers with scene-clustered bootstrap intervals and Holm-corrected tests.
  \item \textbf{Robustness and efficiency verification.} We validate generalization under 5-fold cross-validation, HIDE physical degradations, real nuScenes frames, and single-sample GPU head latency.
\end{itemize}

The remainder of this paper proceeds as follows.
Section~\ref{sec:related} reviews driving VLAs, MoE routing, and adaptive-depth inference.
Section~\ref{sec:motivation} diagnoses routing collapse under sudden hazards.
Section~\ref{sec:method} presents the \method{} architecture and calibration procedure.
Section~\ref{sec:experiments} reports main results, ablations, OOD robustness, efficiency, and case studies.
Section~\ref{sec:conclusion} concludes the paper and states its limitations.

\section{Related Work}
\label{sec:related}

\subsection{Driving Vision-Language-Action Models}
End-to-end autonomous driving has progressed from modular perception-prediction-planning stacks~\cite{uniad,vad} toward unified vision-language-action (VLA) models~\cite{drivevlm,emma,orion}.
Early end-to-end planners combine bird's-eye-view queries with vectorized scene tokens~\cite{uniad,vad} on benchmarks such as nuScenes~\cite{nuscenes}, NAVSIM~\cite{navsim}, and Bench2Drive~\cite{bench2drive}.
However, open-loop displacement metrics often reward ego-state extrapolation rather than causal hazard perception~\cite{egostatus,guo2026cadet}.
Recent driving VLAs address scene reasoning by adapting pretrained multimodal backbones~\cite{qwen25vl} into trajectory-generating policies~\cite{drivelm,opendrivevla}.
Qwen-Drive~\cite{qwendrive} aligns multi-view visual tokens with autoregressive waypoint decoding.
AutoVLA~\cite{autovla} integrates adaptive chain-of-thought reasoning with reinforcement fine-tuning over discrete action tokens.
Impromptu-VLA~\cite{impromptuvla} provides open weights and corner-case driving data for reproducible VLA research.
Other benchmarks examine corner-case object detection~\cite{coda} and closed-loop multi-ability evaluation~\cite{bench2drive}.
Despite strong reasoning on routine scenes, full-depth VLA decoding incurs hundreds to thousands of milliseconds of latency~\cite{reflexvla2026}.
Localized visual evidence in front-view tokens also degrades under camera occlusion, glare, and fog~\cite{guo2026hide}.
Prior VLA planners focus mainly on routine open-loop accuracy.
In contrast, \method{} targets latency-aware sudden-hazard avoidance across multiple frozen VLA backbones.

\subsection{Mixture-of-Experts Routing in Autonomous Driving}
Sparsely gated Mixture-of-Experts (MoE) layers expand parameter capacity at near-constant active computation~\cite{shazeer2017moe,lepikhin2021gshard}.
Each input is dispatched to a small subset of specialized sub-networks.
Switch Transformers simplify routing to Top-1 dispatch and add an auxiliary load-balancing loss to prevent expert collapse~\cite{fedus2022switch}.
Sparse language models such as Mixtral show that Top-2 token routing matches dense models at lower inference FLOPs~\cite{jiang2024mixtral}.
Several recent driving frameworks adopt MoE routing to mitigate multi-task interference and trajectory mode-averaging.
DriveMoE~\cite{drivemoe2026} pairs a scene-specialized vision MoE with a skill-specialized action MoE.
However, its semantic action router still degrades on rare tail maneuvers.
ExpertAD~\cite{expertad2026} introduces a perception adapter and a Mixture of Sparse Experts (MoSE) head to isolate planning skills.
EMoE-Planner~\cite{emoeplanner2026} applies an explicit scene router for interaction-oriented trajectory planning.
MoSE~\cite{mose2025} organizes embodied driving policies into skill-specific experts.
Across these approaches, routing relies on global scene semantics and applies load-balancing penalties uniformly across all experts.
Routine cruising accounts for over 95\% of real-world driving logs.
Global semantic routers therefore absorb rare sudden hazards into majority skill clusters.
\method{} resolves this conflict by isolating an unpenalized safety expert from load-balanced skill experts via a deterministic override.

\subsection{Adaptive Depth, Early Exit, and Confidence Calibration}
Conditional computation across transformer depth reduces inference delay under real-time deadlines~\cite{streaming}.
Early-exit networks such as BranchyNet~\cite{branchynet} and CALM~\cite{calm} attach intermediate classifiers to terminate easy predictions early.
LayerSkip~\cite{layerskip} combines training-time layer dropout with self-speculative early exiting at inference.
Mixture-of-Depths (MoD)~\cite{raposo2024mod} routes a fixed top-capacity subset of tokens through transformer blocks while skipping remaining tokens.
In autonomous driving, DeeAD~\cite{deead} and Nav-EE~\cite{navee} exit transformer layers early when routine navigation predictions stabilize.
Dual-AEB~\cite{dualaeb} combines rule-based emergency braking with multimodal language models.
ReflexVLA~\cite{reflexvla2026} attaches a binary early-exit reflex head to shallow VLA visual representations.
Binary early-exit heads lack multi-expert skill specialization for routine trajectory accuracy.
Token-dropping MoD blocks also lack an explicit safety override for rare emergent obstacles.
Moreover, deep-layer logits from large backbones often exhibit severe overconfidence~\cite{guo2017calibration}, distorting false-brake probability thresholds.
\method{} unifies multi-tier exit extraction (Tiers S through XL) with dual-channel MoE routing.
It further incorporates post-hoc \texttt{float64} validation temperature scaling~\cite{guo2017calibration} to maintain calibrated 2\% false-brake operating points across depths.

\section{Routing Collapse Under Sudden Hazards}
\label{sec:motivation}

\subsection{Routing Audit Protocol}
To evaluate Claim C1, we audit expert routing behavior on the \bench{} benchmark~\cite{reflexvla2026} using Qwen-Drive~\cite{qwendrive}.
The \bench{} test split contains 4,706 frames across 68 scenes.
It includes 1,399 sudden hazards emerging behind static occluders.
It also contains 1,399 matched safe control frames (\texttt{ctrl}) alongside 1,908 unmodified normal frames (\texttt{clean}).
We evaluate four compute tiers corresponding to backbone exit depths $d \in \{0, 8, 16, 32\}$.
On Qwen-Drive, these tiers incur backbone latencies of 36.3\,ms (Tier S), 182.0\,ms (Tier M), 233.9\,ms (Tier L), and 818.1\,ms (Tier XL).
At each tier, we compare three 4-expert architectures trained across three fixed random seeds (0, 1, and 2).
\begin{enumerate}
  \item \textbf{Std-MoE.} A semantic Top-1 router operates on mean-pooled visual tokens with Switch load-balancing loss~\cite{drivemoe2026,fedus2022switch}.
  \item \textbf{Spat-MoE.} A Top-2 router adds spatial-attention pooling alongside Switch load-balancing loss across all four experts.
  \item \textbf{\method{} (Ours).} Our dual-channel architecture pairs a spatial criticality gate with a deterministic bypass to an unpenalized safety expert $E_{\text{safe}}$.
\end{enumerate}

For baseline MoEs, we identify the primary hazard expert $E^*$ on the training split.
Specifically, $E^*$ is the expert achieving the highest training-set hazard precision.
We define the Top-1 misroute rate as the share of test hazards assigned away from $E^*$.
For \method{}, the misroute rate measures test hazards failing to trigger $E_{\text{safe}}$.
We further separate test hazards into correctly routed hits and misrouted cases.
We then measure latency-aware Col@2\%FB separately on each subgroup.

\begin{figure}[htbp]
  \centering
  \includegraphics[width=\linewidth]{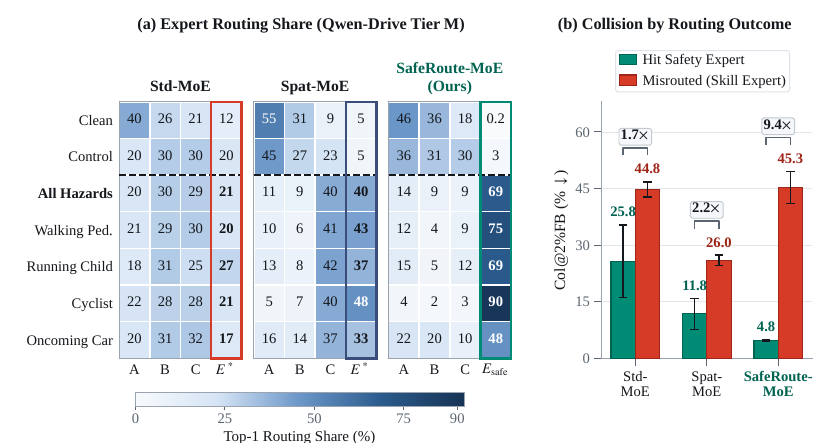}
  \caption{\textbf{Empirical diagnosis of routing collapse on Qwen-Drive Tier M ($d=8$).}
  \textbf{(a)}~Top-1 routing share (\%) across routine frames, hazard aggregates, and four hazard types.
  \textbf{(b)}~Latency-aware Col@2\%FB (\%) separated into hits on the primary safety expert versus misrouted hazards.}
  \label{fig:routing_collapse}
\end{figure}

\subsection{Quantitative Evidence of Routing Collapse}
Table~\ref{tab:routing_diag} and Fig.~\ref{fig:routing_collapse} summarize the routing audit across all four compute tiers.
Std-MoE exhibits severe routing collapse at every exit depth.
Its Top-1 misroute rate reaches 77.6\% on Tier S, 79.1\% on Tier M, 79.8\% on Tier L, and 85.3\% on Tier XL.
In Fig.~\ref{fig:routing_collapse}\textbf{a}, Std-MoE scatters sudden hazards almost uniformly across all four experts on Tier M (20.4\%, 29.5\%, 29.2\%, and 20.9\%).
This allocation nearly duplicates its routing profile on safe control frames (19.8\%, 30.1\%, 30.0\%, and 20.1\%).
Across individual hazard types, Std-MoE routes only 17.5\% of oncoming cars and 20.5\% of walking pedestrians to $E^*$.
Consequently, Std-MoE suffers 61.95\% overall Col@2\%FB on Tier S and 40.77\% on Tier M.

Adding spatial attention in Spat-MoE lowers Top-1 misrouting relative to Std-MoE.
Still, 57.1\% (Tier S), 60.1\% (Tier M), 50.2\% (Tier L), and 50.4\% (Tier XL) of hazards miss $E^*$.
Even under Top-2 dispatch, Spat-MoE misses $E^*$ completely on 26.3\% of Tier S hazards and 15.5\% of Tier M hazards.
On Tier M, Spat-MoE sends only 39.9\% of hazards to $E^*$ while sending 39.8\% to an adjacent skill expert.
For running-child hazards, that adjacent skill expert captures 42.2\% of frames compared to 37.1\% for $E^*$.
Meanwhile, Spat-MoE still routes 4.8\% of clean frames and 5.1\% of control frames into $E^*$.

Fig.~\ref{fig:routing_collapse}\textbf{b} demonstrates that routing outcome directly governs collision survival.
On Tier M, misrouted hazards in Spat-MoE collide at 26.00\%, which is 2.2 times the 11.79\% collision rate of hit hazards.
Across Tiers S through L, misrouted hazards in Spat-MoE suffer 1.5 to 2.2 times higher collision rates than hits.
Even when Top-2 routing blends $E^*$ with a skill expert, diluting the emergency representation degrades braking reliability.

In contrast, \method{} routes 68.9\% of Tier M hazards directly to $E_{\text{safe}}$.
By category, \method{} activates $E_{\text{safe}}$ for 90.2\% of cyclists, 74.9\% of walking pedestrians, and 69.1\% of running children.
On routine frames, \method{} triggers $E_{\text{safe}}$ on only 0.2\% of clean frames and 2.9\% of control frames.
Across Tiers S through L, hit collision rates drop to 2.60\%, 4.82\%, and 5.71\% whenever \method{} routes to $E_{\text{safe}}$.
Overall Col@2\%FB falls to 17.54\% on Tier S, 17.27\% on Tier M, and 14.06\% on Tier L.

% Auto-generated by code/e3_suite/run_e1_e4_e7_e8.py from results/e1_motivation/summary.json
\begin{table}[t]
\centering
\caption{\textbf{Routing Collapse Diagnosis on Qwen-Drive (3 seeds, mean$\pm$std).} Semantic MoEs misroute 50\%--85\% of sudden hazards to non-emergency experts, roughly doubling collision rate compared to correctly routed hazards.}
\label{tab:routing_diag}
\resizebox{\linewidth}{!}{%
\begin{tabular}{llcccc}
\toprule
\rowcolor{HeaderBg}
\textbf{Tier} & \textbf{Method} & \textbf{Top-1 Misroute (\% $\downarrow$)} & \textbf{Col@2\%FB Hit (\% $\downarrow$)} & \textbf{Col@2\%FB Misrouted (\% $\downarrow$)} & \textbf{Overall Col@2\%FB (\% $\downarrow$)} \\
\midrule
Tier S & Std-MoE & 77.6$\pm$9.0 & 54.80$\pm$3.66 & 64.34$\pm$3.30 & 61.95$\pm$1.28 \\
 & Spat-MoE & 57.1$\pm$10.9 & 16.27$\pm$5.21 & 25.83$\pm$1.38 & 21.73$\pm$1.40 \\
\rowcolor{OursBg}  & \textbf{SafeRoute-MoE (Ours)} & 36.2$\pm$4.0 & 2.60$\pm$0.30 & 44.68$\pm$10.35 & 17.54$\pm$2.94 \\
\midrule
Tier M & Std-MoE & 79.1$\pm$1.9 & 25.77$\pm$9.63 & 44.79$\pm$1.99 & 40.77$\pm$1.69 \\
 & Spat-MoE & 60.1$\pm$9.5 & 11.79$\pm$4.12 & 26.00$\pm$1.41 & 20.49$\pm$1.03 \\
\rowcolor{OursBg}  & \textbf{SafeRoute-MoE (Ours)} & 31.1$\pm$3.8 & 4.82$\pm$0.18 & 45.33$\pm$4.23 & 17.27$\pm$0.54 \\
\midrule
Tier L & Std-MoE & 79.8$\pm$3.7 & 13.53$\pm$8.39 & 28.92$\pm$1.90 & 25.45$\pm$0.48 \\
 & Spat-MoE & 50.2$\pm$3.3 & 13.75$\pm$4.99 & 20.55$\pm$4.63 & 17.08$\pm$0.38 \\
\rowcolor{OursBg}  & \textbf{SafeRoute-MoE (Ours)} & 36.5$\pm$5.0 & 5.71$\pm$0.16 & 29.27$\pm$5.28 & 14.06$\pm$1.03 \\
\midrule
Tier XL & Std-MoE & 85.3$\pm$3.1 & 46.03$\pm$15.10 & 47.73$\pm$3.97 & 47.94$\pm$1.97 \\
 & Spat-MoE & 50.4$\pm$6.2 & 27.42$\pm$6.52 & 32.94$\pm$6.57 & 29.83$\pm$0.67 \\
\rowcolor{OursBg}  & \textbf{SafeRoute-MoE (Ours)} & 55.3$\pm$1.9 & 20.44$\pm$1.17 & 41.79$\pm$1.79 & 32.19$\pm$0.33 \\
\bottomrule
\end{tabular}%
}
\end{table}

\subsection{Three Root Causes of Routing Collapse}
Our diagnostic results trace semantic MoE failure to three coupled architectural mechanisms.

\textbf{Long-tail semantic drowning.}
Routine cruising and turning frames dominate autonomous driving datasets.
Global mean pooling averages sparse hazard tokens across dozens of background road patches.
The semantic router therefore partitions global scene layout rather than small emergent obstacles.
Even spatial-attention routers trained jointly for trajectory regression allocate capacity toward road geometry cues shared by hazards and controls.
Separating a dedicated criticality gate from semantic skill clustering removes this interference.

\textbf{Load-balancing dilution.}
Standard MoE training applies Switch load-balancing regularization across all experts~\cite{fedus2022switch,drivemoe2026}.
This auxiliary penalty pulls marginal routing probabilities toward $1/E$ across every expert.
On rare emergency cases, uniform utilization pressure pushes hazard frames into routine skill experts.
It also forces $E^*$ to absorb non-emergency control frames, preventing gradient polarization on sudden hazards.

\textbf{Depth-deadline coupling.}
Running the full 32-layer Qwen-Drive backbone requires 818.1\,ms before action decoding begins.
At Tier XL, even correctly routed hazards in \method{} incur a 20.44\% hit collision rate.
Overall Col@2\%FB climbs to 29.83\% for Spat-MoE and 47.94\% for Std-MoE at Tier XL.
Shallow visual tokens already separate hazards from safe controls before deep transformer layers execute.
Early safety routing at Tiers S, M, or L is therefore essential to preserve physical braking margin.

\section{Method: \method{}}
\label{sec:method}

\begin{figure}[htbp]
  \centering
  \includegraphics[width=\linewidth]{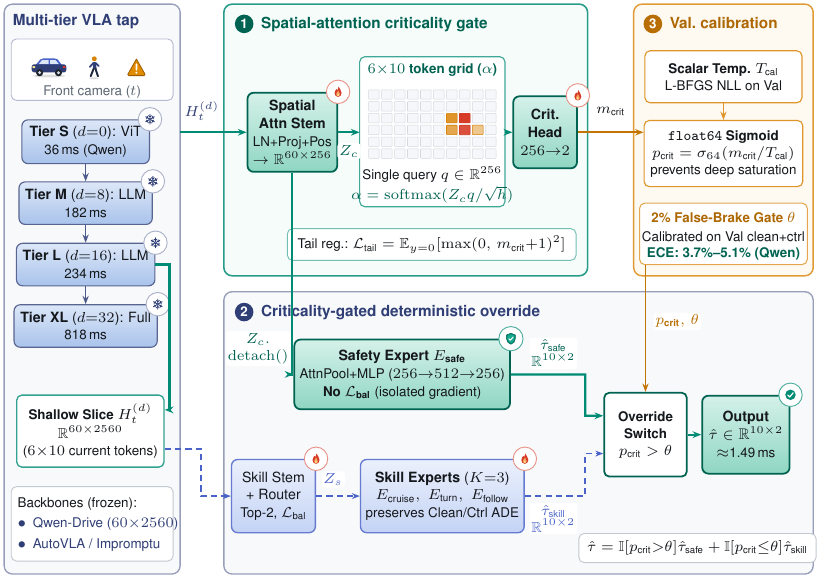}
  \caption{\textbf{Architecture of \method{}.}
  From frozen VLA hidden tokens $H_t^{(d)}$ at exit depth $d$, Component~\textbf{1} extracts a localized hazard score via a 4-query spatial-attention gate with tail-margin regularization.
  Component~\textbf{2} executes a criticality-gated deterministic override to an unpenalized safety expert $E_{\text{safe}}$ while preserving routine accuracy through three load-balanced skill experts.
  Component~\textbf{3} fits scalar temperature $T_{\text{cal}}$ on the validation split in \texttt{float64} precision to prevent deep-tier probability saturation.}
  \label{fig:architecture}
\end{figure}

\subsection{Problem Formulation and Multi-Tier Budget Setting}
\label{sec:method:problem}
We consider a frozen driving VLA backbone processing a four-frame camera history and navigation prompt at time $t$.
The backbone outputs $N$ current front-camera visual tokens $H_t^{(d)} \in \mathbb{R}^{N \times d_{\text{in}}}$ at layer $d$.
To support diverse hardware budgets, we evaluate four compute tiers across each VLA backbone.
Tier S ($d=0$) taps the vision encoder output.
Tiers M ($d=8$) and L ($d=16$) exit from shallow and intermediate transformer layers.
Tier XL ($d=32$ or $d=36$) uses the full-depth backbone representation.
Token geometries are $N=60, d_{\text{in}}=2560$ on Qwen-Drive, $N=120, d_{\text{in}}=2048$ on AutoVLA, and $N=144, d_{\text{in}}=2048$ on Impromptu-VLA.
The routing head maps $H_t^{(d)}$ to a calibrated criticality probability $p_{\text{crit}} \in [0, 1]$.
It also outputs a 10-step 2D trajectory $\hat{\tau} \in \mathbb{R}^{10 \times 2}$ over a 5.0\,s horizon at 0.5\,s intervals.

Safety evaluation models vehicle stopping kinematics under total inference delay $\tau = \tau_{\text{bb}}^{(d)} + \tau_{\text{head}}$~\cite{reflexvla2026}.
Here $\tau_{\text{bb}}^{(d)}$ is the backbone latency at depth $d$ and $\tau_{\text{head}}$ is the routing head latency.
At ego speed $v$, emergency braking begins after an actuation lag $\tau_{\text{lag}} = 0.1\,\text{s}$ with deceleration $a_{\max} = 6.0\,\text{m/s}^2$.
The stopping distance follows a standard kinematic model.
\begin{equation}
  s_{\text{stop}}(v, \tau) = v(\tau + \tau_{\text{lag}}) + \frac{v^2}{2 a_{\max}}.
\end{equation}
An emergent road user appears at longitudinal distance $x_{\text{obj}}$ with oncoming speed $v_o$.
The clear gap $g$ is defined below.
\begin{equation}
  g = x_{\text{obj}} - L_{\text{front}} - \delta_{\text{safe}} - \frac{v_o^2}{2 a_{\max}}.
\end{equation}
Here $v_o = 0$ for pedestrians and cyclists.
The constants $L_{\text{front}} = 3.7\,\text{m}$ and $\delta_{\text{safe}} = 0.5\,\text{m}$ denote front overhang and clearance margin.
Without an emergency brake, the vehicle follows the full-depth planner trajectory $\hat{\tau}_{\text{full}}$ after delay $\tau_{\text{full}}$.
Its traversed distance over horizon $H = 3.0\,\text{s}$ is $s_{\text{plan}} = v\tau_{\text{full}} + \Delta x_{\text{full}}(H)$.
A collision occurs on a hazard frame if $s_{\text{stop}} > g$ under braking or if $s_{\text{plan}} > g$ without braking.
Our objective is to minimize Col@2\%FB on sudden hazards while preserving routine trajectory accuracy (Clean/Ctrl ADE).

\subsection{Shallow Spatial-Attention Safety-Criticality Gate}
\label{sec:method:gate}
Component~1 of Fig.~\ref{fig:architecture} separates hazard detection from semantic skill routing via a dedicated spatial criticality channel.
A projection stem applies LayerNorm with linear projection to width $h=256$ plus learned 2D positional embeddings $P_c \in \mathbb{R}^{N \times h}$.
\begin{equation}
  Z_c = \mathrm{LN}(H_t^{(d)}) W_c + b_c + P_c \in \mathbb{R}^{N \times h}.
\end{equation}
We choose spatial attention pooling instead of global mean pooling because mean pooling dilutes small hazards spanning few patches.
Specifically, we aggregate $Z_c$ using $Q = 4$ learned spatial attention queries $q_1, \dots, q_Q \in \mathbb{R}^h$.
\begin{equation}
  \alpha_{q,n} = \frac{\exp(z_{c,n}^\top q_q / \sqrt{h})}{\sum_{j=1}^N \exp(z_{c,j}^\top q_q / \sqrt{h})}, \qquad
  \bar{z}_c = \mathrm{LN}\!\left(\bigoplus_{q=1}^Q \sum_{n=1}^N \alpha_{q,n} z_{c,n}\right) \in \mathbb{R}^{Qh}.
\end{equation}
Here $\bigoplus$ denotes channel concatenation across the four queries.
Four spatial queries allow complementary heads to attend simultaneously to road-edge occluders and encroaching road users.
A linear classifier $W_{\text{crit}} \in \mathbb{R}^{2 \times Qh}$ follows dropout ($p_{\text{drop}} = 0.2$) and GELU activation to output binary logits $\ell_{\text{crit}}$.
The raw criticality margin is $m_{\text{crit}} = \ell_{\text{crit},1} - \ell_{\text{crit},0}$.

A safety detector operating at a 2\% false-brake budget is sensitive to outlier scores on hard-negative control scenes (\texttt{ctrl}).
In control frames, a road user stands beside an occluder without entering the ego lane.
We add a quadratic tail-margin regularizer during training to suppress false-positive outliers on negative frames.
\begin{equation}
  \mathcal{L}_{\text{tail}} = \mathbb{E}_{y_i = 0}\!\left[w_i \max(0,\, m_{\text{crit},i} + 1.0)^2\right].
\end{equation}
Sample weight $w_i$ equals $2.0$ for hard-negative \texttt{ctrl} frames and $1.0$ for \texttt{clean} frames.
This penalty pushes negative margins below $-1.0$ while leaving positive hazard separation unconstrained.

\subsection{Criticality-Gated Deterministic Override}
\label{sec:method:override}
Component~2 of Fig.~\ref{fig:architecture} implements two decoupled execution branches: an unpenalized safety expert $E_{\text{safe}}$ and a three-expert skill MoE.
The safety expert $E_{\text{safe}}$ receives detached stem features $Z_c.\mathrm{detach}()$.
We detach $Z_c$ so trajectory regression gradients never distort the spatial representation learned by the criticality gate.
Inside $E_{\text{safe}}$, single-query attention pooling ($h=256$) feeds a two-layer GELU MLP ($256 \to 512 \to 256$).
This expert predicts an emergency 10-step trajectory $\hat{\tau}_{\text{safe}} \in \mathbb{R}^{10 \times 2}$ and an auxiliary safety brake logit $b_{\text{safe}}$.

In parallel, the routine skill channel applies a separate stem to produce $Z_s \in \mathbb{R}^{N \times h}$.
A single-query spatial router computes summary $u_s \in \mathbb{R}^h$ and scaled routing logits $\ell_s = W_r u_s / \sqrt{h} + \epsilon$.
Gaussian noise $\epsilon \sim \mathcal{N}(0, 0.1^2)$ encourages router exploration during training and is disabled at inference.
Softmax normalization yields routing probabilities $\pi \in \Delta^{K-1}$ over $K=3$ skill experts ($E_{\text{cruise}}, E_{\text{turn}}, E_{\text{follow}}$).
Each skill expert applies single-query attention pooling followed by a GELU MLP ($256 \to 576 \to 448 \to 20$).
Routine inference dispatches to the Top-$2$ skill experts with renormalized weights.
\begin{equation}
  \hat{\tau}_{\text{skill}} = \sum_{j \in \mathcal{T}_2(\pi)} \frac{\pi_j}{\sum_{m \in \mathcal{T}_2(\pi)} \pi_m} E_j(Z_s).
\end{equation}
We apply the Switch Transformer load-balancing loss~\cite{fedus2022switch} exclusively to the $K=3$ skill experts.
\begin{equation}
  \mathcal{L}_{\text{bal}} = K \sum_{i=1}^K f_i P_i.
\end{equation}
Here $f_i$ denotes the batch fraction assigned Top-1 to skill expert $i$.
$P_i$ denotes its mean routing probability across the batch.
Excluding $E_{\text{safe}}$ from $\mathcal{L}_{\text{bal}}$ preserves balanced specialization among routine maneuvers without diluting emergency gradients.

At inference time, \method{} replaces soft probability mixing with a deterministic override switch.
\begin{equation}
  \hat{\tau} = \mathbb{I}[p_{\text{crit}} > \theta]\,\hat{\tau}_{\text{safe}} + \mathbb{I}[p_{\text{crit}} \le \theta]\,\hat{\tau}_{\text{skill}}.
\end{equation}
We choose deterministic hard switching instead of soft blending because soft mixing leaks routine trajectory drift during emergencies.
When $p_{\text{crit}} > \theta$, single-sample execution skips the skill channel completely.
This bypass cuts active head parameters and reduces median head latency from 1.44\,ms to 0.66\,ms on Qwen-Drive.

\subsection{Joint Training Objective}
\label{sec:method:loss}
We train both channels jointly end-to-end on cached frozen backbone features.
The criticality cross-entropy loss uses sample weights $w_i$ ($2.0$ for \texttt{ctrl}, $1.0$ otherwise).
\begin{equation}
  \mathcal{L}_{\text{crit}} = \frac{1}{B}\sum_{i=1}^B w_i\,\mathrm{CE}(\ell_{\text{crit},i}, y_i).
\end{equation}
We supervise $E_{\text{safe}}$ exclusively on hazard and matched control pairs (\texttt{hc} subset).
This targeted supervision focuses $E_{\text{safe}}$ on occluder-adjacent geometry rather than open-road cruising.
Its auxiliary brake loss $\mathcal{L}_{\text{safe-brk}}$ applies weighted binary cross-entropy to $b_{\text{safe}}$.
Its trajectory loss $\mathcal{L}_{\text{safe-traj}}$ minimizes ADE against a short-stopping target $\tau_{\text{safe}}^*$.
We set $\tau_{\text{safe}}^* = 0.15\,\tau_{\text{gt}}$ when $y_i=1$ and $\tau_{\text{safe}}^* = \tau_{\text{gt}}$ when $y_i=0$.
Meanwhile, $\mathcal{L}_{\text{skill-traj}}$ minimizes ADE on $\hat{\tau}_{\text{skill}}$ exclusively over normal frames ($y_i=0$).
Restricting skill supervision to non-hazard frames prevents sudden-braking targets from shrinking routine cruising trajectories.
The joint training objective combines six terms.
\begin{equation}
  \mathcal{L} = \mathcal{L}_{\text{crit}} + 0.25\,\mathcal{L}_{\text{tail}} + 0.5\,\mathcal{L}_{\text{safe-brk}} + 0.25\,\mathcal{L}_{\text{safe-traj}} + \mathcal{L}_{\text{skill-traj}} + 0.5\,\mathcal{L}_{\text{bal}}.
\end{equation}
We train every model for 40 epochs using AdamW ($\text{lr}=10^{-3}$, weight decay $0.05$, batch size $128$).
We use cosine learning-rate annealing down to $10^{-5}$ and clip gradient norms at $2.0$.

\subsection{Validation Temperature Scaling Across Compute Tiers}
\label{sec:method:calib}
This calibration step is motivated by logit saturation observed in deep VLA layers.
High-magnitude margins saturate \texttt{float32} sigmoid outputs near 1.0, collapsing ranking resolution near the 2\% false-brake quantile.
Component~3 of Fig.~\ref{fig:architecture} applies post-hoc scalar temperature scaling~\cite{guo2017calibration} after training finishes.
We optimize a scalar $T_{\text{cal}} \in [0.1, 50.0]$ on the scene-disjoint validation split in \texttt{float64} precision.
Optimization minimizes binary negative log-likelihood via L-BFGS for up to 60 iterations with strong Wolfe line search.
\begin{equation}
  T_{\text{cal}} = \arg\min_{T \in [0.1, 50.0]} \sum_{i \in \mathcal{D}_{\text{val}}} \mathrm{BCEWithLogits}\!\left(\frac{m_{\text{crit},i}}{T},\, y_i\right).
\end{equation}
At test time, we compute calibrated probabilities in \texttt{float64} precision as $p_{\text{crit}} = \sigma_{64}(m_{\text{crit}} / T_{\text{cal}})$.
We then set the deterministic override threshold $\theta$ to the 98th percentile of $p_{\text{crit}}$ on validation negative (\texttt{clean} and \texttt{ctrl}) frames.
Both $T_{\text{cal}}$ and $\theta$ use only validation scenes.
Zero test information therefore leaks into calibration or threshold selection.

\section{Experiments}
\label{sec:experiments}

\subsection{Experimental Setup and Statistical Protocol}
\label{sec:exp:setup}

\textbf{Benchmarks and data splits.}
Main evaluations use the \bench{} sudden-hazard benchmark~\cite{reflexvla2026}, constructed from nuScenes key frames~\cite{nuscenes}.
\bench{} comprises 15,106 frames partitioned by scene hash into 8,717 training, 1,683 validation, and 4,706 test frames.
The test split spans 68 scenes and contains 1,399 sudden hazards behind static occluders.
These hazards cover four categories: walking pedestrians (366), running children (245), cyclists (336), and oncoming cars (452).
Each hazard pairs with a safe control frame (\texttt{ctrl}, 1,399 test frames) alongside 1,908 unmodified normal frames (\texttt{clean}).
In control frames, the road user stands beside the occluder outside the ego path~\cite{reflexvla2026}.
For out-of-distribution (OOD) testing, we run 5-fold scene-disjoint cross-validation across all 82+ hazard scenes.
We also test zero-shot transfer on 400 matched frames corrupted with HIDE physical degradations~\cite{guo2026hide}.
These corruptions include camera occlusion (severity 3), sun glare (severity 5), and dense fog (severity 4).
Finally, we evaluate zero-shot discrimination on 501 real nuScenes frames (29 road hazards and 472 sidewalk controls).

\textbf{VLA backbones and compute tiers.}
We attach all candidate heads to frozen hidden tokens from three driving VLAs across four compute tiers.
Qwen-Drive~\cite{qwendrive} uses $N=60$ visual tokens and $d_{\text{in}}=2560$ channels.
Its exit depths $d \in \{0, 8, 16, 32\}$ run in 36.3, 182.0, 233.9, and 818.1\,ms.
AutoVLA~\cite{autovla} uses $N=120$ tokens and $d_{\text{in}}=2048$ channels.
Its exit depths $d \in \{0, 8, 16, 36\}$ run in 47.2, 245.8, 255.4, and 2,187.9\,ms.
Impromptu-VLA~\cite{impromptuvla} uses $N=144$ tokens and $d_{\text{in}}=2048$ channels.
Its exit depths $d \in \{0, 8, 16, 36\}$ run in 110.1, 123.5, 124.4, and 7,375.7\,ms.
Tiers S through L operate within real-time reaction budgets.
Tier XL instead captures full-depth autoregressive planning latency.

\textbf{Baselines and statistical protocol.}
We compare \method{} against six parameter-matched heads (2.32\,M to 2.87\,M total parameters).
\begin{enumerate}
  \item \textbf{Dense.} A monolithic spatial-attention MLP head predicts both 10-step waypoints and braking logits.
  \item \textbf{Std-MoE.} A DriveMoE-style semantic Top-1 router operates over mean-pooled tokens with Switch load-balancing loss~\cite{drivemoe2026,fedus2022switch}.
  \item \textbf{MoSE.} An ExpertAD-style Top-2 sparse expert head routes concatenated mean and max pooled features~\cite{expertad2026,mose2025}.
  \item \textbf{MoD.} A Mixture-of-Depths token-routing head processes 50\% token capacity across two residual blocks~\cite{raposo2024mod}.
  \item \textbf{Spat-MoE.} A Top-2 spatial-attention semantic MoE applies Switch load-balancing loss across all four experts.
  \item \textbf{ReflexVLA.} A binary early-exit spatial reflex classifier pairs with a decoupled monolithic trajectory planner~\cite{reflexvla2026}.
\end{enumerate}
Every configuration runs across three fixed seeds (0, 1, and 2), reporting mean and standard deviation.
Primary metrics are Col@2\%FB, Haz/Ctrl AUC, Clean/Ctrl ADE, validation-calibrated FPR@2\% Err, and Expected Calibration Error (ECE).
We compute 1,000-resample 95\% scene-clustered bootstrap confidence intervals across the 68 test scenes.
Pairwise significance tests apply Holm-Bonferroni correction~\cite{holm1979} across all six baselines per tier.
We apply Exact McNemar tests~\cite{mcnemar1947} to collisions and Wilcoxon signed-rank tests~\cite{wilcoxon1945} to ADE.
Scene-bootstrap tests evaluate paired differences on Haz/Ctrl AUC.

\subsection{Multi-Tier and Multi-Backbone Main Results}
\label{sec:exp:main}

% Main Multi-Tier and Multi-Backbone Comparison Matrix (Col@2%FB, generated from results/e2_main/summary.json)
\begin{table*}[t]
\centering
\caption{\textbf{Main Multi-Tier and Multi-Backbone Comparison on Col@2\%FB (\% $\downarrow$, 3-seed mean).} Parameter-matched heads (2.32--2.87\,M) across compute tiers S, M, L, and XL on Qwen-Drive, AutoVLA, and Impromptu-VLA; \textbf{Avg (S--L)} averages the nine real-time tiers (S--L). Best baseline per column is \underline{underlined}; \method{} and $\Delta$ entries improving over the best baseline are in \gain{red bold}, and entries trailing the best baseline in \drop{green}. Complete \texttt{mean$\pm$std} results, Haz/Ctrl AUC, Clean/Ctrl ADE, FPR@2\% Err, and Top-1 Misroute breakdowns appear in Appendix Table~\ref{tab:app_full_e2} (95\% CIs and Holm $p$-values in Table~\ref{tab:stats}).}
\label{tab:main_e2}
\setlength{\tabcolsep}{3.5pt}
\setlength{\aboverulesep}{2.0pt}
\setlength{\belowrulesep}{2.0pt}
\renewcommand{\arraystretch}{1.30}
\resizebox{\textwidth}{!}{%
\begin{tabular}{lcccc@{\hspace{8pt}}cccc@{\hspace{8pt}}cccc@{\hspace{8pt}}c}
\toprule
\rowcolor{HeaderBg}
\textbf{Col@2\%FB (\% $\downarrow$)} & \multicolumn{4}{c}{\textbf{Qwen-Drive}} & \multicolumn{4}{c}{\textbf{AutoVLA}} & \multicolumn{4}{c}{\textbf{Impromptu-VLA}} & \textbf{Real-Time} \\
\rowcolor{HeaderBg}
\textbf{Method} & \textbf{S} & \textbf{M} & \textbf{L} & \textbf{XL} & \textbf{S} & \textbf{M} & \textbf{L} & \textbf{XL} & \textbf{S} & \textbf{M} & \textbf{L} & \textbf{XL} & \textbf{Avg (S--L)} \\
\midrule
Dense & 21.54 & 16.20 & 18.44 & 30.52 & 91.64 & 80.70 & 80.82 & \underline{96.35} & 55.30 & 61.38 & 64.05 & 94.57 & 54.45 \\
Std-MoE~\cite{drivemoe2026} & 61.81 & 40.77 & 25.49 & 47.82 & 91.88 & 90.59 & 90.49 & 97.69 & 86.73 & 85.28 & 83.49 & 94.62 & 72.95 \\
MoSE~\cite{expertad2026} & 22.99 & 19.32 & 18.08 & 30.07 & 91.09 & 81.08 & 79.51 & 97.09 & 59.57 & 60.83 & 61.31 & 94.57 & 54.86 \\
MoD~\cite{raposo2024mod} & \underline{20.30} & \underline{15.96} & \underline{15.94} & 31.74 & 86.66 & 80.82 & 78.53 & 96.55 & 55.28 & 50.25 & \underline{52.01} & 94.57 & 50.64 \\
Spat-MoE & 21.66 & 20.56 & 17.13 & \underline{29.85} & 91.68 & 82.96 & 81.01 & 97.38 & 54.52 & 53.87 & 65.31 & 94.57 & 54.30 \\
ReflexVLA~\cite{reflexvla2026} & 23.49 & 22.33 & 16.77 & 33.19 & \underline{73.74} & \underline{76.01} & \underline{77.01} & 96.64 & \underline{51.82} & \underline{47.13} & 54.82 & \underline{94.47} & \underline{49.24} \\
\midrule
\rowcolor{OursBg} \textbf{SafeRoute-MoE (Ours)} & \gain{17.44} & \drop{17.13} & \gain{14.03} & \drop{32.17} & \gain{71.55} & \gain{68.45} & \gain{75.29} & \drop{96.45} & \gain{49.34} & \drop{51.30} & \gain{43.20} & \drop{94.50} & \gain{45.30} \\
\rowcolor{DeltaBg} \textit{$\Delta$ vs.\ Best Baseline} & \gain{-2.86} & \drop{+1.17} & \gain{-1.91} & \drop{+2.31} & \gain{-2.19} & \gain{-7.55} & \gain{-1.72} & \drop{+0.10} & \gain{-2.48} & \drop{+4.17} & \gain{-8.82} & \drop{+0.02} & \gain{-3.93} \\
\bottomrule
\end{tabular}%
}
\end{table*}

\begin{figure}[htbp]
  \centering
  \includegraphics[width=\linewidth]{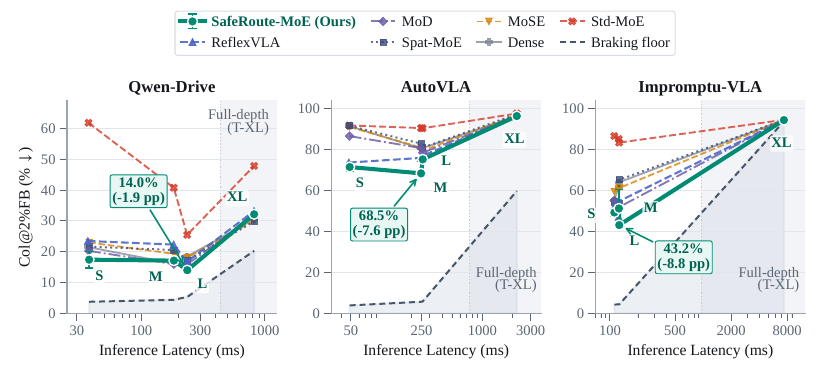}
  \caption{\textbf{Multi-tier latency-collision Pareto frontiers across three VLA backbones.}
  Solid curves trace mean Col@2\%FB across Tiers S, M, L, and XL against total inference latency (log scale).
  Shaded bands denote the physical always-brake lower bound and non-real-time Tier XL regimes.}
  \label{fig:pareto}
\end{figure}

Table~\ref{tab:main_e2}, Table~\ref{tab:stats}, and Fig.~\ref{fig:pareto} report main results across all 12 backbone-tier configurations.
Across the nine real-time settings (Tiers S through L), \method{} lowers mean Col@2\%FB to 45.30\% (vs.\ 49.24\% for ReflexVLA, $-3.93$\,pp). It ranks first on seven of those nine configurations.
Appendix Table~\ref{tab:app_full_e2} provides the complete 96-row breakdown with \texttt{mean$\pm$std} and parameter counts. It also reports head latency, Haz/Ctrl AUC, Clean/Ctrl ADE, FPR@2\% Err, and Top-1 Misroute.
Across all 12 configurations, \method{} achieves the highest Haz/Ctrl AUC in nine settings.
Table~\ref{tab:stats} details 95\% scene-clustered bootstrap confidence intervals and Holm-adjusted Exact McNemar $p$-values across all 72 pairwise comparisons.
Forty-eight comparisons reach Holm-corrected significance favoring \method{} ($p < 0.05$, with 44 at $p < 0.001$).
\method{} achieves simultaneous significance against all six baselines on four cells: Qwen-Drive T-S, Qwen-Drive T-L, AutoVLA T-M, and Impromptu-VLA T-L.

\begin{table}[htbp]
\centering
\caption{\textbf{95\% Scene-Clustered Bootstrap CIs for \method{} Col@2\%FB (\%) and Holm-Adjusted McNemar $p$-Values vs.\ Baselines.}
Rows in \texttt{OursBg} indicate simultaneous significance ($p < 0.05$) against all six baselines. Significant improvements over baselines are shown in \gain{red bold}, significant regressions in \drop{green}, and non-significant ties in black.}
\label{tab:stats}
\resizebox{\linewidth}{!}{%
\begin{tabular}{lccccccc}
\toprule
\rowcolor{HeaderBg}
\textbf{Backbone / Tier} & \textbf{SR 95\% CI} & \textbf{vs.\ Dense} & \textbf{vs.\ Std-MoE} & \textbf{vs.\ MoSE} & \textbf{vs.\ MoD} & \textbf{vs.\ Spat-MoE} & \textbf{vs.\ ReflexVLA} \\
\midrule
\rowcolor{OursBg} \textbf{Qwen-Drive T-S} & [8.2, 27.7] & \gain{2.52$\times$10$^{-3}$} & \gain{2.69$\times$10$^{-157}$} & \gain{4.09$\times$10$^{-13}$} & \gain{1.28$\times$10$^{-4}$} & \gain{1.28$\times$10$^{-4}$} & \gain{2.99$\times$10$^{-17}$} \\
Qwen-Drive T-M & [8.5, 25.6] & 1.38$\times$10$^{-1}$ & \gain{4.67$\times$10$^{-74}$} & 1.38$\times$10$^{-1}$ & 4.98$\times$10$^{-1}$ & \gain{1.88$\times$10$^{-4}$} & \gain{6.01$\times$10$^{-19}$} \\
\rowcolor{OursBg} \textbf{Qwen-Drive T-L} & [6.7, 22.8] & \gain{1.92$\times$10$^{-12}$} & \gain{2.52$\times$10$^{-26}$} & \gain{3.43$\times$10$^{-8}$} & \gain{4.22$\times$10$^{-4}$} & \gain{8.36$\times$10$^{-7}$} & \gain{1.14$\times$10$^{-4}$} \\
Qwen-Drive T-XL & [16.9, 48.0] & \drop{1.63$\times$10$^{-2}$} & \gain{1.78$\times$10$^{-41}$} & \drop{4.53$\times$10$^{-4}$} & 4.06$\times$10$^{-1}$ & \drop{1.63$\times$10$^{-2}$} & 4.06$\times$10$^{-1}$ \\
\midrule
AutoVLA T-S & [59.0, 83.0] & \gain{2.76$\times$10$^{-50}$} & \gain{7.10$\times$10$^{-61}$} & \gain{6.18$\times$10$^{-63}$} & \gain{6.72$\times$10$^{-44}$} & \gain{1.33$\times$10$^{-47}$} & 1.93$\times$10$^{-1}$ \\
\rowcolor{OursBg} \textbf{AutoVLA T-M} & [54.4, 81.1] & \gain{3.02$\times$10$^{-20}$} & \gain{8.22$\times$10$^{-73}$} & \gain{6.43$\times$10$^{-26}$} & \gain{4.71$\times$10$^{-37}$} & \gain{2.82$\times$10$^{-34}$} & \gain{3.32$\times$10$^{-14}$} \\
AutoVLA T-L & [63.9, 86.3] & \gain{1.97$\times$10$^{-8}$} & \gain{1.11$\times$10$^{-41}$} & \gain{8.32$\times$10$^{-6}$} & \gain{1.40$\times$10$^{-3}$} & \gain{2.30$\times$10$^{-7}$} & 2.55$\times$10$^{-1}$ \\
AutoVLA T-XL & [92.8, 99.2] & 1.00$\times$10$^{0}$ & \gain{3.20$\times$10$^{-3}$} & 3.49$\times$10$^{-1}$ & 4.88$\times$10$^{-1}$ & 2.16$\times$10$^{-1}$ & 1.00$\times$10$^{0}$ \\
\midrule
Impromptu-VLA T-S & [40.2, 59.3] & \gain{4.75$\times$10$^{-6}$} & \gain{2.82$\times$10$^{-130}$} & \gain{1.24$\times$10$^{-10}$} & \gain{6.63$\times$10$^{-3}$} & \gain{3.11$\times$10$^{-5}$} & 2.07$\times$10$^{-1}$ \\
Impromptu-VLA T-M & [42.4, 60.7] & \gain{9.46$\times$10$^{-10}$} & \gain{6.19$\times$10$^{-86}$} & \gain{1.25$\times$10$^{-6}$} & \drop{1.84$\times$10$^{-17}$} & \gain{1.25$\times$10$^{-6}$} & \drop{1.13$\times$10$^{-11}$} \\
\rowcolor{OursBg} \textbf{Impromptu-VLA T-L} & [33.5, 52.9] & \gain{6.10$\times$10$^{-38}$} & \gain{9.30$\times$10$^{-135}$} & \gain{7.28$\times$10$^{-37}$} & \gain{3.96$\times$10$^{-14}$} & \gain{4.93$\times$10$^{-43}$} & \gain{7.82$\times$10$^{-24}$} \\
Impromptu-VLA T-XL & [82.1, 100.0] & 1.00$\times$10$^{0}$ & 1.00$\times$10$^{0}$ & 1.00$\times$10$^{0}$ & 1.00$\times$10$^{0}$ & 1.00$\times$10$^{0}$ & 1.00$\times$10$^{0}$ \\
\midrule
\rowcolor{DeltaBg} \textbf{Holm Sig.\ Wins ($p<0.05$)} & -- & \gain{8 / 12} & \gain{11 / 12} & \gain{8 / 12} & \gain{7 / 12} & \gain{9 / 12} & \gain{5 / 12} \\
\bottomrule
\end{tabular}%
}
\end{table}

\textbf{Qwen-Drive.}
On Tier S ($d=0$, 36\,ms), \method{} reaches \EtwoQwenTierSSafeRouteColMean\% Col@2\%FB.
This result improves upon MoD (\EtwoQwenTierSMoDColMean\%) by 2.86 percentage points and Std-MoE (\EtwoQwenTierSStdMoEColMean\%) by 44.37 percentage points.
On Tier L ($d=16$, 234\,ms), \method{} lowers Col@2\%FB to \EtwoQwenTierLSafeRouteColMean\% with the tightest scene-clustered interval ([6.7, 22.8]\%).
On Tier S, \method{} also achieves \EtwoQwenTierSSafeRouteAucMean{} Haz/Ctrl AUC, 0.025 points higher than ReflexVLA.
On Tier M ($d=8$, 182\,ms), \method{} attains the lowest Clean/Ctrl ADE of \EtwoQwenTierMSafeRouteAdeMean\,m (vs.\ \EtwoQwenTierMSpatMoEAdeMean\,m for Spat-MoE).
However, MoD edges ahead of \method{} on Tier M Col@2\%FB (\EtwoQwenTierMMoDColMean\% vs.\ \EtwoQwenTierMSafeRouteColMean\%, $p = 0.498$).
Validation temperature scaling reduces ECE across all Qwen-Drive tiers from 6.48\%--9.19\% down to 3.37\%--5.14\%.
Routine Clean/Ctrl ADE remains close to the best baseline across tiers (4.58 to 5.40\,m).

\textbf{AutoVLA and Impromptu-VLA.}
AutoVLA uses 120 visual tokens with 2048 channels.
Impromptu-VLA uses 144 tokens with slower vision encoding.
Despite these architectural differences, \method{} ranks first in Col@2\%FB on all three real-time tiers of AutoVLA (S, M, and L).
It also ranks first on Tiers S and L of Impromptu-VLA.
On AutoVLA Tier M, \method{} reduces Col@2\%FB to \EtwoAutoVLATierMSafeRouteColMean\%, improving by 7.55 percentage points over ReflexVLA (\EtwoAutoVLATierMReflexVLAColMean\%, $p = 3.32 \times 10^{-14}$).
On Impromptu-VLA Tier L, \method{} reaches \EtwoImpromptuTierLSafeRouteColMean\% Col@2\%FB, beating MoD (\EtwoImpromptuTierLMoDColMean\%) by 8.82 percentage points ($p = 3.96 \times 10^{-14}$).
On Impromptu-VLA Tier L, Haz/Ctrl AUC also rises from \EtwoImpromptuTierLReflexVLAAucMean{} (ReflexVLA) to \EtwoImpromptuTierLSafeRouteAucMean{}.
On Impromptu-VLA Tier M, one seed exhibits higher threshold variance (9.38\% std), leaving ReflexVLA lower on mean Col@2\%FB (\EtwoImpromptuTierMReflexVLAColMean\% vs.\ \EtwoImpromptuTierMSafeRouteColMean\%).
Even on that tier, \method{} achieves the highest Haz/Ctrl AUC (\EtwoImpromptuTierMSafeRouteAucMean{} vs.\ \EtwoImpromptuTierMMoDAucMean{}).
Deep AutoVLA exits benefit most from temperature scaling ($T_{\text{cal}} = 9.02$ to $23.79$), cutting ECE from 17.00\%--25.90\% to 7.73\%--9.72\%.

\textbf{Tier XL braking floor saturation.}
Full-depth Tier XL execution requires 818.1\,ms on Qwen-Drive, 2,187.9\,ms on AutoVLA, and 7,375.7\,ms on Impromptu-VLA.
The ego vehicle travels forward throughout backbone inference, pushing the kinematic always-brake floor upward (Fig.~\ref{fig:pareto}).
This physical lower bound reaches 20.30\% on Qwen-Drive, 59.83\% on AutoVLA, and 93.85\% on Impromptu-VLA.
On AutoVLA and Impromptu-VLA Tier XL, all seven methods saturate near the physical floor (96.35\%--97.69\% and 94.47\%--94.62\% Col@2\%FB).
On Qwen-Drive Tier XL, \method{} retains the top Haz/Ctrl AUC (\EtwoQwenTierXLSafeRouteAucMean{}).
Meanwhile, Spat-MoE and MoSE achieve slightly lower Col@2\%FB (\EtwoQwenTierXLSpatMoEColMean\% and \EtwoQwenTierXLMoSEColMean\% vs.\ \EtwoQwenTierXLSafeRouteColMean\%).
These results confirm that early exit at Tiers S, M, or L is physically necessary for real-time hazard braking.

\subsection{Ablation Study, Calibration Diagnostics, and Sensitivity Analysis}
\label{sec:exp:ablation}

% Auto-generated by code/e3_suite/run_e3_ablation.py from results/e3_ablation/summary.json
\begin{table*}[t]
\centering
\caption{\textbf{Ablation Study on Qwen-Drive Tiers M ($d=8$) and L ($d=16$) (3 seeds, mean$\pm$std).} Each component ablation isolates one architectural choice against Full SafeRoute-MoE ($E{=}4$). $\Delta$ vs.\ Full shows improvements in \gain{red bold} and degradations in \drop{green}.}
\label{tab:ablation}
\resizebox{\textwidth}{!}{%
\begin{tabular}{llccccccc}
\toprule
\rowcolor{HeaderBg}
\textbf{Tier} & \textbf{Variant} & \textbf{Params (M)} & \textbf{Col@2\%FB (\% $\downarrow$)} & \textbf{Val-Cal Col (\% $\downarrow$)} & \textbf{Haz/Ctrl AUC ($\uparrow$)} & \textbf{Clean/Ctrl ADE (m $\downarrow$)} & \textbf{FPR@2\% Err (pp $\downarrow$)} & \textbf{ECE (\% $\downarrow$)} \\
\midrule
\rowcolor{OursBg} \textbf{T-M} ($d=8$) & \textbf{Full SafeRoute-MoE ($E{=}4$)} & 2.87 & \textbf{17.13$\pm$0.61} & \textbf{21.35$\pm$2.96} & \textbf{0.929$\pm$0.006} & \textbf{4.85$\pm$0.01} & \textbf{0.66} & \textbf{3.37} \\
 & w/o Deterministic Override (Soft) & 2.87 & \drop{18.27$\pm$1.05} & \gain{19.51$\pm$1.82} & \drop{0.927$\pm$0.003} & \drop{4.98$\pm$0.05} & \gain{0.47} & \gain{2.07} \\
 & w/o Spatial Attn Gate (MeanPool) & 2.87 & \drop{41.82$\pm$1.28} & \drop{41.84$\pm$0.61} & \drop{0.820$\pm$0.002} & \drop{5.00$\pm$0.04} & \gain{0.13} & \drop{7.57} \\
 & + Load-Balance Loss on $E_{\text{safe}}$ & 2.87 & \drop{18.32$\pm$0.97} & \gain{21.23$\pm$2.43} & \drop{0.928$\pm$0.004} & \drop{4.89$\pm$0.02} & \gain{0.49} & \gain{2.25} \\
 & w/o Val Temp Scaling & 2.87 & \drop{17.20$\pm$0.49} & \gain{21.35$\pm$2.96} & \drop{0.928$\pm$0.006} & \gain{4.85$\pm$0.01} & \gain{0.66} & \drop{6.60} \\
 & Expert Count $E{=}2$ (1 Safe + 1 Skill) & 2.04 & \drop{18.68$\pm$0.45} & \drop{22.44$\pm$3.73} & \gain{0.929$\pm$0.001} & \drop{4.94$\pm$0.02} & \gain{0.62} & \gain{2.64} \\
 & Expert Count $E{=}8$ (1 Safe + 7 Skill) & 4.54 & \drop{18.70$\pm$1.14} & \gain{20.75$\pm$2.14} & \drop{0.929$\pm$0.004} & \gain{4.83$\pm$0.04} & \gain{0.36} & \gain{2.72} \\
\midrule
\rowcolor{OursBg} \textbf{T-L} ($d=16$) & \textbf{Full SafeRoute-MoE ($E{=}4$)} & 2.87 & \textbf{14.03$\pm$0.98} & \textbf{25.45$\pm$3.42} & \textbf{0.940$\pm$0.004} & \textbf{4.58$\pm$0.01} & \textbf{1.34} & \textbf{4.63} \\
 & w/o Deterministic Override (Soft) & 2.87 & \drop{14.11$\pm$1.40} & \gain{24.42$\pm$2.56} & \drop{0.939$\pm$0.005} & \drop{4.78$\pm$0.16} & \drop{1.36} & \gain{4.58} \\
 & w/o Spatial Attn Gate (MeanPool) & 2.87 & \drop{27.90$\pm$0.41} & \drop{47.84$\pm$0.62} & \drop{0.877$\pm$0.002} & \drop{4.63$\pm$0.04} & \drop{1.81} & \drop{4.71} \\
 & + Load-Balance Loss on $E_{\text{safe}}$ & 2.87 & \gain{13.46$\pm$0.78} & \drop{28.81$\pm$3.40} & \gain{0.941$\pm$0.008} & \drop{4.58$\pm$0.03} & \drop{1.54} & \gain{4.44} \\
 & w/o Val Temp Scaling & 2.87 & \drop{14.11$\pm$1.00} & \gain{25.42$\pm$3.39} & \drop{0.940$\pm$0.004} & \gain{4.58$\pm$0.01} & \gain{1.34} & \drop{6.48} \\
 & Expert Count $E{=}2$ (1 Safe + 1 Skill) & 2.04 & \drop{14.51$\pm$1.47} & \drop{30.81$\pm$5.28} & \drop{0.937$\pm$0.001} & \gain{4.54$\pm$0.03} & \drop{1.54} & \drop{5.15} \\
 & Expert Count $E{=}8$ (1 Safe + 7 Skill) & 4.54 & \gain{13.72$\pm$1.25} & \gain{24.95$\pm$3.85} & \drop{0.938$\pm$0.006} & \gain{4.54$\pm$0.05} & \drop{1.47} & \drop{5.16} \\
\bottomrule
\end{tabular}%
}
\end{table*}

Table~\ref{tab:ablation} evaluates each architectural choice against Full \method{} ($E=4$) on Qwen-Drive Tiers M and L.

\textbf{Spatial-attention gate.}
To evaluate spatial pooling, we replace the 4-query attention gate with global mean pooling (MeanPool).
Removing spatial attention causes the largest degradation across every safety metric.
Col@2\%FB jumps from 17.13\% to 41.82\% on Tier M and from 14.03\% to 27.90\% on Tier L.
Haz/Ctrl AUC also drops from 0.929 to 0.820 on Tier M and from 0.940 to 0.877 on Tier L.

\textbf{Deterministic override and load-balancing exclusion.}
Replacing deterministic override with soft probability weighting (Soft) raises Tier M Col@2\%FB from 17.13\% to 18.27\%.
Soft blending also degrades Clean/Ctrl ADE from 4.85\,m to 4.98\,m on Tier M and from 4.58\,m to 4.78\,m on Tier L.
Applying Switch load-balancing loss to $E_{\text{safe}}$ (+ Load-Balance Loss) increases Tier M Col@2\%FB to 18.32\%.
On Tier L, adding load balance raises validation-calibrated collision from 25.45\% to 28.81\%.

\textbf{Temperature scaling and expert count.}
Removing post-hoc validation temperature scaling leaves ranking unchanged (17.20\% vs.\ 17.13\% Col@2\%FB on Tier M).
However, calibration quality degrades sharply without temperature scaling.
ECE nearly doubles from 3.37\% to 6.60\% on Tier M and rises from 4.63\% to 6.48\% on Tier L.
Reducing total experts to $E=2$ (1 safety + 1 skill) increases Tier M Col@2\%FB to 18.68\% and Tier L validation-calibrated collision to 30.81\%.
Increasing total experts to $E=8$ expands parameters from 2.87\,M to 4.54\,M without improving Tier M Col@2\%FB (18.70\% vs.\ 17.13\%).
Thus, $E=4$ (1 safety expert plus 3 skill experts) provides the best balance between safety and parameter efficiency.

\textbf{Cross-tier validation temperature calibration.}
Table~\ref{tab:calib} isolates post-hoc \texttt{float64} validation temperature scaling across all 12 backbone-tier settings.
Fitted temperatures $T_{\text{cal}}$ grow monotonically with exit depth on Qwen-Drive (4.81 to 5.97) and AutoVLA (9.02 to 23.79).
Across all 12 configurations, calibration cuts mean ECE by 5.97 percentage points (from 13.10\% down to 7.13\%).
The largest improvement occurs on AutoVLA Tier XL, where ECE falls by 18.17 percentage points (25.90\% to 7.73\%).
Under validation-calibrated thresholding, mean test false-brake rate remains conservative at 1.50\% (0.89 percentage points mean error).

\begin{table}[htbp]
\centering
\caption{\textbf{Validation Temperature Scaling Diagnostics Across All Backbones and Compute Tiers (3 seeds, mean).}
Calibrated \texttt{float64} ECE and $\Delta$ ECE vs.\ uncalibrated \texttt{float32} predictions show consistent improvements in \gain{red bold}; validation-calibrated Col@2\%FB shifts relative to oracle Col@2\%FB are marked in \gain{red bold} (lower) or \drop{green} (higher).}
\label{tab:calib}
\resizebox{\linewidth}{!}{%
\begin{tabular}{lcccccccc}
\toprule
\rowcolor{HeaderBg}
\textbf{Backbone / Tier} & \textbf{$T_{\text{cal}}$} & \textbf{Uncal ECE (\% $\downarrow$)} & \textbf{Cal ECE (\% $\downarrow$)} & \textbf{$\Delta$ ECE (pp $\downarrow$)} & \textbf{Oracle Col (\% $\downarrow$)} & \textbf{Val-Cal Col (\% $\downarrow$)} & \textbf{Val-Cal FB (\%)} & \textbf{FPR Err (pp $\downarrow$)} \\
\midrule
Qwen-Drive T-S & 4.81$\pm$0.07 & 6.72 & \gain{3.72} & \gain{-2.99} & 17.44 & \drop{24.16} & 1.15 & 0.85 \\
Qwen-Drive T-M & 5.08$\pm$0.33 & 6.60 & \gain{3.37} & \gain{-3.24} & 17.13 & \drop{21.35} & 1.34 & 0.66 \\
Qwen-Drive T-L & 5.30$\pm$0.46 & 6.48 & \gain{4.63} & \gain{-1.85} & 14.03 & \drop{25.45} & 0.66 & 1.34 \\
Qwen-Drive T-XL & 5.97$\pm$0.52 & 9.19 & \gain{5.14} & \gain{-4.05} & 32.17 & \drop{45.87} & 0.34 & 1.66 \\
\midrule
AutoVLA T-S & 9.77$\pm$0.81 & 17.00 & \gain{9.72} & \gain{-7.28} & 71.55 & \drop{76.72} & 1.31 & 0.69 \\
AutoVLA T-M & 9.02$\pm$0.02 & 17.32 & \gain{8.72} & \gain{-8.59} & 68.45 & \drop{83.54} & 0.44 & 1.56 \\
AutoVLA T-L & 10.11$\pm$0.22 & 18.76 & \gain{8.22} & \gain{-10.54} & 75.29 & \drop{79.75} & 1.33 & 0.67 \\
AutoVLA T-XL & 23.79$\pm$2.16 & 25.90 & \gain{7.73} & \gain{-18.17} & 96.45 & \gain{94.95} & 3.24 & 1.24 \\
\midrule
Impromptu-VLA T-S & 5.85$\pm$0.23 & 12.14 & \gain{7.07} & \gain{-5.07} & 49.34 & \gain{45.01} & 2.45 & 0.45 \\
Impromptu-VLA T-M & 6.10$\pm$0.16 & 11.55 & \gain{8.51} & \gain{-3.04} & 51.30 & \gain{50.94} & 1.95 & 0.65 \\
Impromptu-VLA T-L & 5.97$\pm$0.21 & 10.72 & \gain{8.76} & \gain{-1.96} & 43.20 & \drop{52.32} & 1.49 & 0.51 \\
Impromptu-VLA T-XL & 7.99$\pm$0.11 & 14.85 & \gain{9.99} & \gain{-4.85} & 94.50 & \gain{94.42} & 2.35 & 0.35 \\
\midrule
\rowcolor{OursBg} \textbf{Mean (12 Settings)} & -- & 13.10 & \gain{7.13} & \gain{-5.97} & 52.57 & \drop{57.87} & 1.50 & 0.89 \\
\bottomrule
\end{tabular}%
}
\end{table}

\begin{figure}[htbp]
  \centering
  \includegraphics[width=\linewidth]{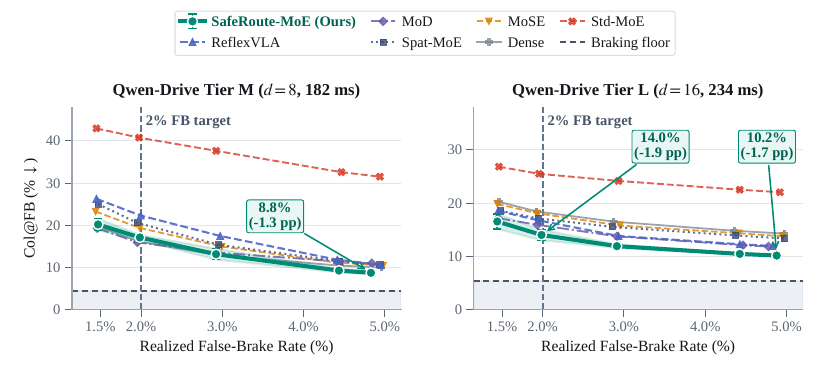}
  \caption{\textbf{False-brake operating-point sensitivity on Qwen-Drive Tiers M ($d=8$) and L ($d=16$).}
  Each curve plots mean Col@FB (\% $\downarrow$) across realized false-brake rates from 1.5\% to 5.0\%, with shaded bands denoting $\pm 1$ standard deviation for \method{}.}
  \label{fig:sensitivity}
\end{figure}

\textbf{Operating-point sensitivity.}
Fig.~\ref{fig:sensitivity} sweeps the false-brake budget from 1.5\% to 5.0\% on Qwen-Drive Tiers M and L.
On Tier L, \method{} stays below all baselines across the full operating curve.
It reaches 16.56\% collision at 1\% FB, 14.03\% at 2\% FB, and 10.17\% at 5\% FB (1.70 percentage points below MoD).
On Tier M at 5\% FB, \method{} lowers collision to 8.77\%, beating Dense (10.03\%) and Std-MoE (31.52\%).
We also evaluate strict validation-calibrated thresholding with zero test leakage at the 2\% target.
On Tier M, \method{} achieves 21.35\% collision at a 1.34\% realized test false-brake rate.
Every baseline suffers higher validation-calibrated collision on Tier M (25.11\% for ReflexVLA up to 43.22\% for Std-MoE).

\subsection{OOD Generalization and Head Efficiency}
\label{sec:exp:ood_eff}

% Auto-generated by code/e3_suite/run_e5_ood_eval.py from results/e5_ood/summary.json
\begin{table*}[t]
\centering
\caption{\textbf{OOD Generalization, HIDE Physical Degradations, and 5-Fold Scene-Disjoint CV on Qwen-Drive Tier M ($d=8$) and Tier L ($d=16$).} Zero-shot evaluation under HIDE Occlusion (sev.\ 3), Glare (sev.\ 5), and Fog (sev.\ 4) reports Col@2\%FB (\% $\downarrow$) and Haz/Ctrl AUC ($\uparrow$); Real nuScenes reports zero-shot hazard vs.\ sidewalk AUC; 5-Fold CV averages across all 82+ hazard scenes. Gains over best baseline are shown in \gain{red bold} and regressions in \drop{green}.}
\label{tab:ood}
\resizebox{\textwidth}{!}{%
\begin{tabular}{llcccccc}
\toprule
\rowcolor{HeaderBg}
\textbf{Tier} & \textbf{Method} & \textbf{5-Fold CV Col (\% $\downarrow$)} & \textbf{5-Fold CV AUC ($\uparrow$)} & \textbf{HIDE Occl Col (\% $\downarrow$)} & \textbf{HIDE Glare Col (\% $\downarrow$)} & \textbf{HIDE Fog Col (\% $\downarrow$)} & \textbf{Real nuScenes AUC ($\uparrow$)} \\
\midrule
\textbf{T-M} & Dense (Monolithic) & 23.69$\pm$10.43 & 0.920$\pm$0.029 & \underline{36.04$\pm$3.12} & 31.25$\pm$1.35 & 16.67$\pm$0.29 & 0.813$\pm$0.040 \\
 & Std-MoE~\cite{drivemoe2026} & 40.15$\pm$6.45 & 0.820$\pm$0.045 & 57.92$\pm$1.18 & 62.50$\pm$5.89 & 42.50$\pm$2.34 & 0.758$\pm$0.002 \\
 & MoSE~\cite{expertad2026} & 28.12$\pm$12.72 & 0.913$\pm$0.035 & 42.50$\pm$3.06 & 29.58$\pm$1.28 & 18.96$\pm$1.06 & 0.827$\pm$0.008 \\
 & MoD~\cite{raposo2024mod} & 26.88$\pm$13.70 & 0.916$\pm$0.035 & 40.00$\pm$0.51 & 29.38$\pm$2.70 & 18.12$\pm$1.53 & \underline{0.828$\pm$0.029} \\
 & Spat-MoE (Spatial+LB) & 26.67$\pm$13.61 & 0.915$\pm$0.034 & 40.42$\pm$0.29 & 32.08$\pm$2.36 & 17.71$\pm$1.06 & 0.820$\pm$0.010 \\
 & ReflexVLA & \underline{21.88$\pm$8.73} & \underline{0.922$\pm$0.031} & 42.50$\pm$1.84 & \underline{25.83$\pm$1.06} & \underline{16.46$\pm$0.59} & 0.703$\pm$0.003 \\
\rowcolor{OursBg}  & \textbf{SafeRoute-MoE (Ours)} & \drop{24.81$\pm$10.34} & \gain{0.927$\pm$0.029} & \gain{33.54$\pm$0.78} & \drop{29.79$\pm$3.32} & \gain{16.25$\pm$1.02} & \drop{0.734$\pm$0.017} \\
\rowcolor{DeltaBg}  & \textit{$\Delta$ vs.\ Best Baseline} & \drop{+2.93} & \gain{+0.005} & \gain{-2.50} & \drop{+3.96} & \gain{-0.21} & \drop{-0.094} \\
\midrule
\textbf{T-L} & Dense (Monolithic) & 24.37$\pm$14.49 & 0.913$\pm$0.042 & 37.08$\pm$1.47 & 28.54$\pm$1.06 & 18.33$\pm$1.06 & 0.787$\pm$0.048 \\
 & Std-MoE~\cite{drivemoe2026} & 29.99$\pm$10.66 & 0.862$\pm$0.018 & 46.46$\pm$0.29 & 38.54$\pm$2.30 & 32.29$\pm$0.78 & 0.700$\pm$0.012 \\
 & MoSE~\cite{expertad2026} & 24.35$\pm$15.44 & 0.917$\pm$0.044 & 38.54$\pm$2.41 & 26.88$\pm$0.51 & 19.38$\pm$0.51 & \underline{0.796$\pm$0.017} \\
 & MoD~\cite{raposo2024mod} & 23.93$\pm$14.44 & 0.920$\pm$0.043 & \underline{33.54$\pm$1.06} & 25.00$\pm$0.88 & 17.92$\pm$1.18 & 0.771$\pm$0.029 \\
 & Spat-MoE (Spatial+LB) & \underline{23.69$\pm$14.45} & 0.912$\pm$0.042 & 35.62$\pm$1.02 & \underline{24.38$\pm$2.65} & 17.50$\pm$0.00 & 0.775$\pm$0.015 \\
 & ReflexVLA & 25.96$\pm$9.33 & \underline{0.923$\pm$0.025} & 35.62$\pm$1.35 & 28.96$\pm$0.29 & \underline{17.08$\pm$0.78} & 0.628$\pm$0.013 \\
\rowcolor{OursBg}  & \textbf{SafeRoute-MoE (Ours)} & \drop{24.86$\pm$13.08} & \gain{0.928$\pm$0.029} & \gain{32.71$\pm$2.06} & \drop{37.71$\pm$10.07} & \gain{15.42$\pm$0.78} & \drop{0.698$\pm$0.031} \\
\rowcolor{DeltaBg}  & \textit{$\Delta$ vs.\ Best Baseline} & \drop{+1.17} & \gain{+0.005} & \gain{-0.83} & \drop{+13.33} & \gain{-1.67} & \drop{-0.097} \\
\bottomrule
\end{tabular}%
}
\end{table*}

\textbf{Out-of-distribution generalization.}
Table~\ref{tab:ood} reports 5-fold cross-validation alongside zero-shot HIDE corruptions~\cite{guo2026hide} and real nuScenes transfer.
The evaluation covers scene-disjoint splits as well as physical occlusion, glare, and fog perturbations.
Across 5-fold scene-disjoint cross-validation over 82+ hazard scenes, \method{} obtains the highest Haz/Ctrl AUC on Tier M (0.927) and Tier L (0.928).
Std-MoE degrades sharply in cross-validation, reaching 40.15\% Col@2\%FB on Tier M.
Under HIDE occlusion (severity 3), \method{} achieves the lowest Col@2\%FB on Tier M (33.54\% vs.\ 36.04\% Dense).
On Tier L under occlusion, \method{} also ranks first at 32.71\% vs.\ 33.54\% for MoD.
Under zero-shot HIDE fog (severity 4), \method{} again ranks first on Tier M (16.25\%) and Tier L (15.42\%).
Localized spatial queries focus on visible hazard silhouettes, explaining robustness under partial occlusion and moderate fog.
Intense bright blooms under severe sun glare (HIDE severity 5) over-activate unadapted spatial queries.
Consequently, \method{} Col@2\%FB rises to 29.79\% on Tier M and 37.71\% on Tier L (vs.\ 25.83\% ReflexVLA and 24.38\% Spat-MoE).
\method{} scores 0.734 AUC on Tier M over zero-shot real nuScenes frames (29 hazards vs.\ 472 sidewalk controls).
On Tier L, \method{} reaches 0.698 AUC compared to 0.796 for MoSE and 0.775 for Spat-MoE.
Without target-domain calibration, MoD (0.828) and MoSE generalize better on unadapted sidewalk pedestrian negatives.

% Auto-generated by code/e3_suite/run_e6_efficiency.py from results/e6_efficiency/summary.json
\begin{table*}[t]
\centering
\caption{\textbf{Head Efficiency Benchmark on Uncontended A100 GPU (Qwen-Drive, $d_{\text{in}}{=}2560, N{=}60$ tokens).} Single-sample ($B{=}1$) FLOPs, head latency (p50/p95), and peak head VRAM ($B{=}1$ inference / $B{=}128$ training). SafeRoute-MoE reports both routine path (Skill MoE) and emergency bypass path ($E_{\text{safe}}$).}
\label{tab:efficiency}
\resizebox{\textwidth}{!}{%
\begin{tabular}{lccccccc}
\toprule
\rowcolor{HeaderBg}
\textbf{Method} & \textbf{Total Params (M)} & \textbf{Active Params (M)} & \textbf{FLOPs (M)} & \textbf{Lat p50 (ms)} & \textbf{Lat p95 (ms)} & \textbf{Infer VRAM (MB)} & \textbf{Train VRAM (MB)} \\
\midrule
Dense (Monolithic) & 2.79 & 2.79 & 82.9 & 0.40 & 0.42 & 12.9 & 269.3 \\
Std-MoE~\cite{drivemoe2026} & 2.85 & 0.72 & 5.7 & 0.98 & 1.01 & 12.5 & 164.8 \\
MoSE~\cite{expertad2026} & 2.64 & 1.73 & 82.6 & 1.47 & 1.48 & 12.5 & 261.0 \\
MoD~\cite{raposo2024mod} & 2.86 & 2.86 & 142.8 & 1.28 & 1.32 & 14.0 & 344.3 \\
Spat-MoE (Spatial+LB) & 2.69 & 1.68 & 82.7 & 1.47 & 1.48 & 12.5 & 261.6 \\
ReflexVLA & 2.81 & 2.81 & 160.2 & 0.57 & 0.58 & 12.9 & 343.3 \\
\rowcolor{OursBg} \textbf{SafeRoute-MoE (Ours)} & 2.87 & 2.19 / 0.95 & 160.0 / 79.4 & 1.44 / 0.66 & 1.47 / 0.67 & 13.3 & 344.1 \\
\bottomrule
\end{tabular}%
}
\end{table*}

\textbf{Head efficiency.}
Table~\ref{tab:efficiency} benchmarks single-sample ($B=1$) compute on an uncontended A100 GPU for Qwen-Drive ($d_{\text{in}}=2560, N=60$).
It reports parameter counts, FLOPs, latency, and VRAM.
Measurements capture both routine skill routing and emergency override execution.
On the routine skill path, \method{} uses 2.19\,M active parameters and 160.0\,M FLOPs.
Its median head latency is 1.44\,ms (1.47\,ms p95) with 13.3\,MB inference VRAM.
On emergency bypass ($p_{\text{crit}} > \theta$), skipping the skill channel reduces active parameters to 0.95\,M.
Emergency bypass FLOPs drop simultaneously to 79.4\,M.
Bypass median latency drops to 0.66\,ms (0.67\,ms p95), matching ReflexVLA speed.
Across all three VLA backbones, routine head latency stays within 1.43 to 1.44\,ms (Appendix~\ref{sec:app:eff}).

\subsection{Qualitative Analysis and Hazard-Type Breakdown}
\label{sec:exp:qual_breakdown}

\begin{figure}[htbp]
  \centering
  \includegraphics[width=\linewidth]{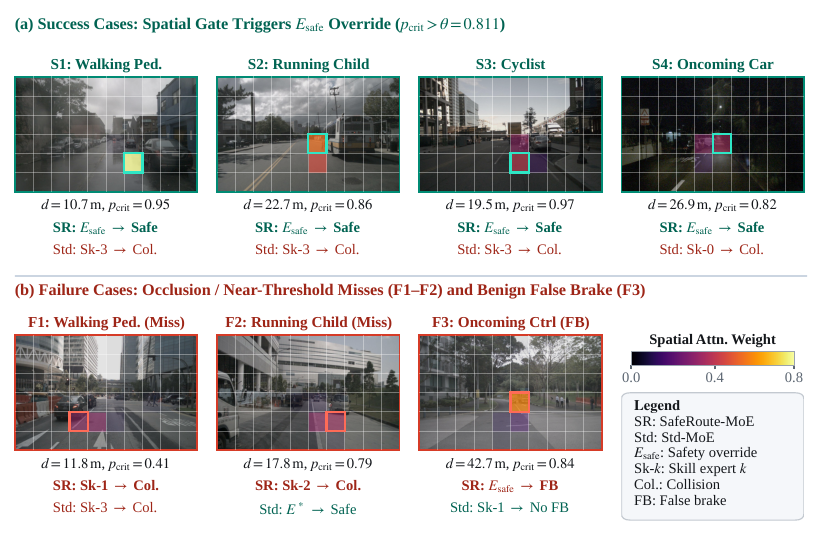}
  \caption{\textbf{Qualitative attention and routing comparison on Qwen-Drive Tier M ($\theta = 0.811$).}
  \textbf{(a)}~Four successful emergency bypasses (S1--S4) localize the emergent road user across $6\times 10$ visual tokens.
  \textbf{(b)}~Three failure cases expose heavy occlusion (F1), near-threshold speed (F2), and distant headlight false braking (F3).}
  \label{fig:qualitative}
\end{figure}

\textbf{Qualitative cases.}
Fig.~\ref{fig:qualitative} examines four successful hazard interventions and three failure cases on Qwen-Drive Tier M (validation threshold $\theta = 0.811$).
On scene-0573 (walking pedestrian, 6.53\,m gap, 4.89\,m stop distance), \method{} focuses attention on the pedestrian ($p_{\text{crit}} = 0.951$) and stops safely.
Both Std-MoE and Spat-MoE misroute scene-0573, causing Std-MoE to collide.
\method{} also triggers $E_{\text{safe}}$ and prevents collision on scene-0069 (running child, $p_{\text{crit}} = 0.859$) and scene-0565 (cyclist, $p_{\text{crit}} = 0.966$).
On scene-1105 (oncoming car, $p_{\text{crit}} = 0.816$), \method{} stops cleanly while both Std-MoE and Spat-MoE collide.
The three failure cases clarify concrete failure modes.
On scene-0043 (walking pedestrian, visible share 0.341), heavy occlusion lowers criticality to $p_{\text{crit}} = 0.414$, missing the threshold.
On scene-0054 (running child at 8.40\,m/s), the score reaches $p_{\text{crit}} = 0.795$, falling just below $\theta = 0.811$.
A distant headlight on scene-0021 (control oncoming car at 42.67\,m) triggers $p_{\text{crit}} = 0.844$, causing a false brake.

\begin{figure}[htbp]
  \centering
  \includegraphics[width=\linewidth]{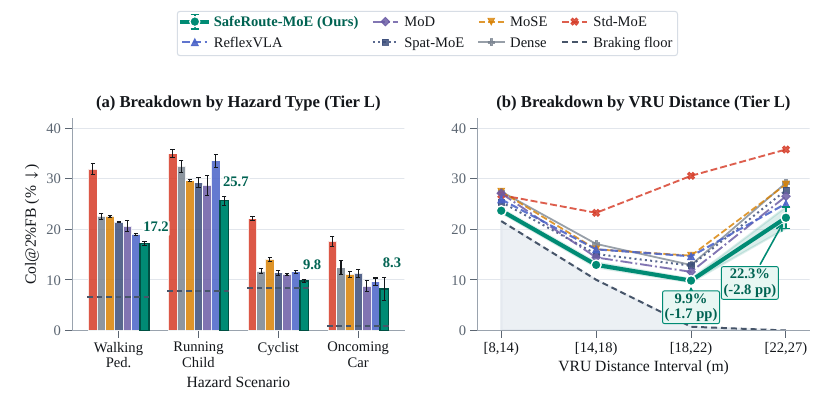}
  \caption{\textbf{Subgroup Col@2\%FB breakdown on Qwen-Drive Tier L.}
  \textbf{(a)}~Collision rate across four hazard scenarios compared against the physical braking floor.
  \textbf{(b)}~Collision rate across vulnerable road user (VRU) distance intervals, showing lowest risk in medium-range encounters.}
  \label{fig:breakdown}
\end{figure}

\textbf{Hazard-type and kinematic breakdown.}
Table~\ref{tab:breakdown} and Fig.~\ref{fig:breakdown} break down Col@2\%FB across all seven methods on Qwen-Drive Tiers M and L.
On Tier L, \method{} achieves the lowest collision rate across every hazard type and every speed interval.
Specifically, Tier L Col@2\%FB falls by 1.82 percentage points on walking pedestrians (17.21\% vs.\ 19.03\% ReflexVLA).
On running children, Tier L Col@2\%FB drops by 2.99 percentage points (25.71\% vs.\ 28.71\% MoD).
On cyclists and oncoming cars, Tier L Col@2\%FB reaches 9.82\% (-1.29\,pp vs.\ MoD) and 8.26\% (-0.52\,pp vs.\ MoD).
At high speeds ($[8, 16)$\,m/s), \method{} lowers Tier L collision by 3.29 percentage points over MoD (33.24\% vs.\ 36.53\%).
On Tier M, \method{} leads the $[4, 6)$\,m/s band (6.21\%, 2.02 points below MoD).
On Tier M, it beats Std-MoE, Spat-MoE, and ReflexVLA.
This gain holds across every hazard category.
Meanwhile, Dense and MoD retain slight edges on Tier M running children and oncoming cars.
Across VRU distance bins on Tier L (Fig.~\ref{fig:breakdown}\textbf{b}), \method{} lowers collision to 9.88\% in $[18, 22)$\,m and 22.32\% in $[22, 27)$\,m.
High-speed close-range encounters ($v \ge 8\,\text{m/s}$, $x_{\text{obj}} < 15\,\text{m}$) remain bounded by the kinematic stopping floor (12.33\% to 17.71\%).

\begin{table}[htbp]
\centering
\caption{\textbf{Per-Scenario and Per-Speed Col@2\%FB (\% $\downarrow$) Breakdown on Qwen-Drive Tiers M ($d=8$) and L ($d=16$) (3 seeds, mean).}
Best baseline per column is \underline{underlined}. \texttt{OursBg} and $\Delta$ vs.\ Best Baseline rows highlight improvements in \gain{red bold} and regressions in \drop{green}.}
\label{tab:breakdown}
\resizebox{\linewidth}{!}{%
\begin{tabular}{llcccccccc}
\toprule
\rowcolor{HeaderBg}
\textbf{Tier} & \textbf{Method} & \textbf{Walk Ped.} & \textbf{Run Child} & \textbf{Cyclist} & \textbf{Oncoming} & \textbf{$[0,4)$\,m/s} & \textbf{$[4,6)$\,m/s} & \textbf{$[6,8)$\,m/s} & \textbf{$[8,16)$\,m/s} \\
\midrule
\textbf{T-M} ($d=8$) & Dense (Monolithic) & \underline{20.40} & 28.84 & \underline{8.73} & 11.50 & \underline{0.00} & 9.57 & 16.92 & \underline{30.23} \\
 & Std-MoE~\cite{drivemoe2026} & 52.28 & 63.95 & 34.13 & 23.82 & 0.57 & 39.21 & 48.60 & 51.69 \\
 & MoSE~\cite{expertad2026} & 24.68 & 29.25 & 13.59 & 14.01 & \underline{0.00} & 10.66 & 22.97 & 33.52 \\
 & MoD~\cite{raposo2024mod} & 21.22 & \underline{26.39} & 11.41 & \underline{9.44} & \underline{0.00} & \underline{8.23} & \underline{16.85} & 30.87 \\
 & Spat-MoE (Spatial+LB) & 26.05 & 33.06 & 13.39 & 14.75 & 0.38 & 11.84 & 24.98 & 34.16 \\
 & ReflexVLA~\cite{reflexvla2026} & 27.14 & 36.19 & 15.48 & 16.00 & 0.77 & 11.34 & 28.15 & 37.17 \\
\rowcolor{OursBg} & \textbf{\method{} (Ours)} & \drop{21.22} & \drop{30.20} & \drop{9.42} & \drop{12.46} & \drop{0.38} & \gain{6.21} & \drop{20.37} & \drop{32.88} \\
\rowcolor{DeltaBg} & \textit{$\Delta$ vs.\ Best Baseline} & \drop{+0.82} & \drop{+3.81} & \drop{+0.69} & \drop{+3.02} & \drop{+0.38} & \gain{-2.02} & \drop{+3.53} & \drop{+2.65} \\
\midrule
\textbf{T-L} ($d=16$) & Dense (Monolithic) & 22.59 & 32.52 & 11.71 & 12.46 & \underline{0.00} & 8.06 & 17.71 & 39.45 \\
 & Std-MoE~\cite{drivemoe2026} & 31.97 & 34.97 & 22.12 & 17.63 & 0.38 & 17.04 & 26.13 & 45.84 \\
 & MoSE~\cite{expertad2026} & 22.59 & 29.66 & 14.09 & 11.14 & 0.19 & 7.89 & 17.64 & 38.26 \\
 & MoD~\cite{raposo2024mod} & 20.67 & \underline{28.71} & \underline{11.11} & \underline{8.78} & 0.38 & 6.13 & \underline{13.97} & \underline{36.53} \\
 & Spat-MoE (Spatial+LB) & 21.49 & 29.25 & 11.41 & 11.28 & \underline{0.00} & 7.14 & 16.27 & 37.26 \\
 & ReflexVLA~\cite{reflexvla2026} & \underline{19.03} & 33.61 & 11.61 & 9.66 & \underline{0.00} & \underline{4.20} & 18.21 & 36.62 \\
\rowcolor{OursBg} & \textbf{\method{} (Ours)} & \gain{17.21} & \gain{25.71} & \gain{9.82} & \gain{8.26} & \gain{0.00} & \gain{3.44} & \gain{13.25} & \gain{33.24} \\
\rowcolor{DeltaBg} & \textit{$\Delta$ vs.\ Best Baseline} & \gain{-1.82} & \gain{-2.99} & \gain{-1.29} & \gain{-0.52} & \gain{0.00} & \gain{-0.76} & \gain{-0.72} & \gain{-3.29} \\
\bottomrule
\end{tabular}%
}
\end{table}

\section{Conclusion}
\label{sec:conclusion}

This paper diagnoses sudden-hazard routing collapse in Mixture-of-Experts (MoE) driving vision-language-action (VLA) models and presents \method{}.
Diagnostic audits on \bench{} show that standard semantic MoE routers misroute 77.6\% to 85.3\% of sudden hazards.
Even spatially attentive semantic routers still misroute 50.2\% to 60.1\% of hazards, more than doubling Tier M collision rates on misrouted cases (26.00\% vs.\ 11.79\%).
\method{} resolves this failure by decoupling a 4-query spatial criticality gate from semantic skill routing.
It deterministically overrides routine routing to activate an isolated safety expert free from load-balancing dilution.
Post-hoc \texttt{float64} validation temperature scaling further stabilizes criticality probabilities across shallow and deep compute tiers.
Over nine real-time settings (Tiers S through L) across three backbones, \method{} ranks first in Col@2\%FB on seven settings.
Across all 12 tier configurations, \method{} ranks first in hazard-versus-control AUC in nine settings.
Forty-eight of 72 pairwise comparisons reach Holm-corrected significance ($p < 0.05$).
The routing head adds 1.44 to 1.51\,ms routine latency (0.66\,ms on emergency bypass).
It also preserves Clean/Ctrl ADE and generalizes under HIDE physical occlusion and fog.

\paragraph{Limitations.}
Four boundary conditions bound the current results.
First, full-depth Tier XL execution requires 818.1\,ms on Qwen-Drive, 2,187.9\,ms on AutoVLA, and 7,375.7\,ms on Impromptu-VLA.
These delays push the kinematic always-brake floor to 20.30\%, 59.83\%, and 93.85\%, saturating all routing heads at Tier XL.
Second, under zero-shot HIDE severity-5 sun glare, intense bright blooms over-activate the unadapted spatial gate.
This over-activation raises \method{} Col@2\%FB to 29.79\% on Tier M and 37.71\% on Tier L (trailing Spat-MoE at 24.38\% on Tier L).
Third, on unadapted real nuScenes frames (29 hazards versus 472 sidewalk controls), \method{} reaches 0.734 AUC on Tier M.
On Tier L, \method{} achieves 0.698 AUC, trailing MoD (0.828) and MoSE (0.796) on zero-shot sidewalk negatives.
Fourth, the \bench{} validation split contains 70.0\% hard-negative control frames among negatives (693 of 990), compared to 42.3\% in test (1,399 of 3,307).
Applying the validation-calibrated threshold to Qwen-Drive Tier XL therefore shifts the test false-brake rate to 0.34\% and raises validation-calibrated collision from 32.17\% to 45.87\%.
Finally, evaluation relies on open-loop latency-aware kinematics rather than closed-loop traffic simulation.
Future work will investigate glare-invariant feature normalization and online quantile adaptation under negative-ratio shift.
We also plan to validate \method{} inside closed-loop interactive driving simulators.

\bibliographystyle{plainnat}
\bibliography{references}

\appendix
\section{Additional Results and Implementation Details}
\label{sec:appendix}

\subsection{Backbone Specifications and Dataset Splits}
\label{sec:app:specs}
Table~\ref{tab:app_backbones} summarizes token geometries alongside exit depths and GPU latencies across all three driving VLA backbones.
Backbone timing profiles represent median uncontended single-frame inference latency measured up to each exit depth.
Table~\ref{tab:app_splits} summarizes sample counts across the \bench{} partitions and both OOD evaluation sets.
The validation split contains 70.0\% hard-negative \texttt{ctrl} frames among negatives (693 of 990).
The test split contains 42.3\% \texttt{ctrl} frames among negatives (1,399 of 3,307).
This compositional difference explains why validation-calibrated 2\% thresholds yield conservative test false-brake rates (0.34\% to 1.34\%) on Qwen-Drive in Table~\ref{tab:calib}.

\begin{table}[htbp]
\centering
\caption{\textbf{Backbone feature dimensions, exit depths, and latency profiles (ms).}}
\label{tab:app_backbones}
\resizebox{\linewidth}{!}{%
\begin{tabular}{lccccccc}
\toprule
\rowcolor{HeaderBg}
\textbf{Backbone} & \textbf{Tokens $N$} & \textbf{Dim $d_{\text{in}}$} & \textbf{T-S ($d=0$)} & \textbf{T-M ($d=8$)} & \textbf{T-L ($d=16$)} & \textbf{T-XL ($d=32/36$)} \\
\midrule
Qwen-Drive~\cite{qwendrive} & 60 & 2560 & 36.29\,ms & 182.03\,ms & 233.88\,ms & 818.05\,ms \\
AutoVLA~\cite{autovla} & 120 & 2048 & 47.22\,ms & 245.79\,ms & 255.36\,ms & 2187.94\,ms \\
Impromptu-VLA~\cite{impromptuvla} & 144 & 2048 & 110.08\,ms & 123.46\,ms & 124.41\,ms & 7375.72\,ms \\
\bottomrule
\end{tabular}%
}
\end{table}

\begin{table}[htbp]
\centering
\caption{\textbf{Dataset composition and negative-sample proportions across evaluation splits.}}
\label{tab:app_splits}
\resizebox{\linewidth}{!}{%
\begin{tabular}{lccccc}
\toprule
\rowcolor{HeaderBg}
\textbf{Split / Subset} & \textbf{Total} & \textbf{Hazard ($y=1$)} & \textbf{Control (\texttt{ctrl})} & \textbf{Clean (\texttt{clean})} & \textbf{Ctrl Share of Neg.} \\
\midrule
\bench{} Train & 8,717 & 3,494 & 3,494 & 1,729 & 66.9\% \\
\bench{} Validation & 1,683 & 693 & 693 & 297 & 70.0\% \\
\bench{} Test & 4,706 & 1,399 & 1,399 & 1,908 & 42.3\% \\
HIDE OOD Subset~\cite{guo2026hide} & 400 & 160 & 160 & 80 & 66.7\% \\
Real nuScenes Zero-Shot & 501 & 29 & 472 (sidewalk) & 0 & 100.0\% \\
\bottomrule
\end{tabular}%
}
\end{table}

\subsection{Architecture Dimensions and Training Hyperparameters}
\label{sec:app:hparams}
Every candidate head projects backbone tokens $H_t^{(d)} \in \mathbb{R}^{N \times d_{\text{in}}}$ into hidden width $h = 256$.
Each stem applies LayerNorm with a linear projection plus learned positional embeddings $P \in \mathbb{R}^{N \times h}$.
Baseline dimensions are matched closely to \method{} (2.32\,M to 2.87\,M parameters).
\begin{itemize}
  \item \textbf{Dense.} Single-query spatial pooling feeds a three-layer GELU MLP ($256 \to 1024 \to 1024 \to 768$). Separate linear heads predict 20 trajectory coordinates and 1 brake logit.
  \item \textbf{Std-MoE.} Mean token pooling with LayerNorm feeds a Top-1 linear router with jitter ($\sigma = 0.1$). Four experts map $d_{\text{in}} \to 256 \to 192$.
  \item \textbf{MoSE.} Concatenated mean and max stem summaries feed a two-layer MLP router ($512 \to 256 \to 4$). Top-2 dispatch selects among four spatial experts ($256 \to 608 \to 480$).
  \item \textbf{MoD.} Two residual Mixture-of-Depths blocks apply 4-head self-attention and $4\times$ FFN at 50\% token capacity. A spatial-attention MLP ($256 \to 768 \to 512$) predicts final outputs.
  \item \textbf{Spat-MoE.} A single-query spatial router applies Top-2 dispatch across four spatial-attention experts ($256 \to 640 \to 512$).
  \item \textbf{ReflexVLA.} A binary spatial reflex stem ($256 \to 2$) runs alongside a monolithic trajectory planner ($256 \to 1024 \to 768 \to 512$).
  \item \textbf{\method{}.} A 4-query spatial criticality gate ($1024 \to 2$, dropout $0.2$) pairs with a detached safety expert ($256 \to 512 \to 256$). Three Top-2 skill experts ($256 \to 576 \to 448$) handle routine frames.
\end{itemize}
All models train for 40 epochs using AdamW ($\text{lr} = 10^{-3}$, weight decay $0.05$, batch size $128$).
Cosine annealing decays the learning rate to $10^{-5}$, with gradient norm clipping at $2.0$.
Control frames (\texttt{ctrl}) receive sample weight $w = 2.0$.
Baseline heads use brake loss weight $\lambda_{\text{brake}} = 4.0$ and Switch load-balance weight $\alpha_{\text{bal}} = 1.0$.

\subsection{Head Efficiency on AutoVLA and Impromptu-VLA}
\label{sec:app:eff}
Table~\ref{tab:app_eff} extends the single-sample ($B=1$) efficiency benchmark to AutoVLA and Impromptu-VLA on an uncontended A100 GPU.
AutoVLA runs with $d_{\text{in}}=2048$ and $N=120$ tokens.
Impromptu-VLA uses $d_{\text{in}}=2048$ and $N=144$ tokens.
Head latency stays nearly constant across backbones: 1.43\,ms (routine) and 0.66\,ms (bypass) on AutoVLA.
On Impromptu-VLA, median head latency is 1.44\,ms (routine) and 0.66\,ms (bypass).

\begin{table}[htbp]
\centering
\caption{\textbf{Head efficiency on AutoVLA and Impromptu-VLA (uncontended A100 GPU).}}
\label{tab:app_eff}
\resizebox{\linewidth}{!}{%
\begin{tabular}{llccccccc}
\toprule
\rowcolor{HeaderBg}
\textbf{Backbone} & \textbf{Method} & \textbf{Total (M)} & \textbf{Active (M)} & \textbf{FLOPs (M)} & \textbf{p50 (ms)} & \textbf{p95 (ms)} & \textbf{Infer (MB)} & \textbf{Train (MB)} \\
\midrule
AutoVLA & Dense & 2.68 & 2.68 & 130.1 & 0.40 & 0.42 & 13.6 & 416.8 \\
 & Std-MoE~\cite{drivemoe2026} & 2.32 & 0.59 & 4.6 & 0.98 & 1.03 & 11.2 & 250.0 \\
 & MoSE~\cite{expertad2026} & 2.53 & 1.61 & 129.8 & 1.46 & 1.48 & 13.0 & 416.4 \\
 & MoD~\cite{raposo2024mod} & 2.74 & 2.74 & 253.0 & 1.25 & 1.27 & 13.8 & 617.1 \\
 & Spat-MoE & 2.58 & 1.57 & 129.8 & 1.46 & 1.48 & 13.2 & 416.7 \\
 & ReflexVLA~\cite{reflexvla2026} & 2.57 & 2.57 & 254.6 & 0.57 & 0.58 & 13.2 & 550.1 \\
\rowcolor{OursBg} & \textbf{\method{}} & 2.64 & 1.96 / 0.83 & 254.6 / 126.9 & 1.43 / 0.66 & 1.48 / 0.67 & 13.6 & 551.9 \\
\midrule
Impromptu-VLA & Dense & 2.68 & 2.68 & 155.2 & 0.40 & 0.41 & 14.2 & 496.9 \\
 & Std-MoE~\cite{drivemoe2026} & 2.32 & 0.59 & 4.6 & 0.98 & 0.99 & 11.5 & 298.0 \\
 & MoSE~\cite{expertad2026} & 2.53 & 1.62 & 154.9 & 1.47 & 1.50 & 13.4 & 496.4 \\
 & MoD~\cite{raposo2024mod} & 2.75 & 2.75 & 303.3 & 1.26 & 1.30 & 14.2 & 737.9 \\
 & Spat-MoE & 2.58 & 1.57 & 155.0 & 1.46 & 1.50 & 13.6 & 496.7 \\
 & ReflexVLA~\cite{reflexvla2026} & 2.59 & 2.59 & 304.9 & 0.57 & 0.58 & 14.4 & 656.2 \\
\rowcolor{OursBg} & \textbf{\method{}} & 2.65 & 1.97 / 0.84 & 305.1 / 152.1 & 1.44 / 0.66 & 1.47 / 0.67 & 14.0 & 658.1 \\
\bottomrule
\end{tabular}%
}
\end{table}

\subsection{Five-Fold Scene-Disjoint Cross-Validation Breakdown}
\label{sec:app:cv}
Table~\ref{tab:app_cv} details fold-by-fold counts and \method{} metrics across the 5-fold scene-disjoint cross-validation benchmark on Qwen-Drive.
Each fold holds out 13 to 19 hazard scenes spanning 591 to 1,459 test hazard frames.
On Folds 0, 1, 2, and 4, \method{} maintains Haz/Ctrl AUC between 0.916 and 0.957.
Tier L collision drops as low as 12.38\% on Fold 2 and 17.83\% on Fold 1.
Fold 3 holds out a smaller validation split (884 frames) alongside harder test scenarios (1,459 hazards across 16 scenes).
This split skew increases Fold 3 Col@2\%FB to 41.10\% on Tier M and 50.03\% on Tier L across all competing models.
Averaged across all five folds, \method{} attains the highest mean Haz/Ctrl AUC on both Tier M (0.927) and Tier L (0.928).

\begin{table}[htbp]
\centering
\caption{\textbf{Fold-by-fold 5-fold scene-disjoint CV breakdown for \method{} on Qwen-Drive (3 seeds, mean).}}
\label{tab:app_cv}
\resizebox{\linewidth}{!}{%
\begin{tabular}{lccccccccc}
\toprule
\rowcolor{HeaderBg}
\textbf{Fold} & \textbf{Train} & \textbf{Val} & \textbf{Test} & \textbf{Test Haz} & \textbf{Haz Scenes} & \textbf{T-M Col (\%)} & \textbf{T-M AUC} & \textbf{T-L Col (\%)} & \textbf{T-L AUC} \\
\midrule
Fold 0 & 12,030 & 1,157 & 1,919 & 591 & 13 & 28.93 & 0.944 & 22.56 & 0.949 \\
Fold 1 & 9,754 & 1,672 & 3,680 & 1,352 & 17 & 26.63 & 0.931 & 17.83 & 0.957 \\
Fold 2 & 9,789 & 2,075 & 3,242 & 1,228 & 19 & 14.69 & 0.949 & 12.38 & 0.943 \\
Fold 3 & 10,658 & 884 & 3,564 & 1,459 & 16 & 41.10 & 0.870 & 50.03 & 0.877 \\
Fold 4 & 10,845 & 1,560 & 2,701 & 956 & 17 & 12.69 & 0.942 & 21.51 & 0.916 \\
\midrule
\rowcolor{OursBg} \textbf{Mean} & 10,615 & 1,470 & 3,021 & 1,117 & 16.4 & 24.81 & 0.927 & 24.86 & 0.928 \\
\bottomrule
\end{tabular}%
}
\end{table}

\subsection{Complete Multi-Tier and Multi-Backbone Results}
\label{sec:app:full_e2}
Table~\ref{tab:app_full_e2} reports the full 96-row per-tier and per-backbone results summarized in Table~\ref{tab:main_e2}. It lists parameter counts, head latency, \texttt{mean$\pm$std} Col@2\%FB, Haz/Ctrl AUC, Clean/Ctrl ADE, FPR@2\% Err, and Top-1 Misroute.

% Auto-generated by code/e2/make_e2_tables.py from results/e2_main/summary.json
\begin{table}[p]
\centering
\caption{\textbf{Complete Multi-Tier and Multi-Backbone Results (3 seeds, mean$\pm$std).} Parameter-matched heads ($\approx$2.3--2.9M) evaluated across compute tiers S/M/L/XL on Qwen-Drive, AutoVLA, and Impromptu-VLA. Best baseline per tier is \underline{underlined}. \texttt{OursBg} and $\Delta$ vs.\ Best Baseline rows highlight improvements over the best baseline in \gain{red bold} and entries trailing the best baseline in \drop{green}. Holm-corrected Exact McNemar significance vs.\ SafeRoute-MoE on Col@2\%FB: $^{*}p<0.05$, $^{**}p<0.01$, $^{***}p<0.001$.}
\label{tab:app_full_e2}
\resizebox{\linewidth}{!}{%
\begin{tabular}{llccccccc}
\toprule
\rowcolor{HeaderBg}
\textbf{Backbone / Tier} & \textbf{Method} & \textbf{Params (M)} & \textbf{Lat (ms)} & \textbf{Col@2\%FB (\% $\downarrow$)} & \textbf{Haz/Ctrl AUC ($\uparrow$)} & \textbf{Clean/Ctrl ADE (m $\downarrow$)} & \textbf{FPR@2\% Err (pp $\downarrow$)} & \textbf{Top-1 Misroute (\% $\downarrow$)} \\
\midrule
\textbf{Qwen-Drive} T-S ($d=0$, 36ms) & Dense (Monolithic) & 2.79 & 0.42 & 21.54$\pm$1.99$^{**}$ & 0.917$\pm$0.002 & \underline{5.19$\pm$0.07} & 1.66 & -- \\
 & Std-MoE~\cite{drivemoe2026} & 2.85 & 0.99 & 61.81$\pm$1.46$^{***}$ & 0.651$\pm$0.004 & 5.71$\pm$0.04 & 1.27 & 77.6 \\
 & MoSE~\cite{expertad2026} & 2.64 & 1.49 & 22.99$\pm$1.31$^{***}$ & 0.912$\pm$0.002 & 5.22$\pm$0.03 & 1.35 & \underline{17.0} \\
 & MoD~\cite{raposo2024mod} & 2.86 & 1.31 & \underline{20.30$\pm$0.70}$^{***}$ & 0.917$\pm$0.004 & 5.34$\pm$0.04 & 1.06 & -- \\
 & Spat-MoE (Spatial+LB) & 2.69 & 1.50 & 21.66$\pm$1.26$^{***}$ & 0.915$\pm$0.005 & 5.34$\pm$0.09 & 1.85 & 57.1 \\
 & ReflexVLA & 2.81 & 0.58 & 23.49$\pm$0.50$^{***}$ & \underline{0.919$\pm$0.001} & 5.56$\pm$0.11 & \underline{0.89} & -- \\
\rowcolor{OursBg}  & \textbf{SafeRoute-MoE (Ours)} & 2.87 & 1.46 & \gain{17.44$\pm$2.74} & \gain{0.944$\pm$0.003} & \drop{5.40$\pm$0.07} & \gain{0.85} & \drop{36.2} \\
\rowcolor{DeltaBg}  & \textit{$\Delta$ vs.\ Best Baseline} & -- & -- & \gain{-2.86} & \gain{+0.025} & \drop{+0.21} & \gain{-0.04} & \drop{+19.2} \\
\midrule
\textbf{Qwen-Drive} T-M ($d=8$, 182ms) & Dense (Monolithic) & 2.79 & 0.42 & 16.20$\pm$1.45 & \underline{0.945$\pm$0.003} & 5.11$\pm$0.10 & 1.19 & -- \\
 & Std-MoE~\cite{drivemoe2026} & 2.85 & 0.99 & 40.77$\pm$1.58$^{***}$ & 0.817$\pm$0.004 & 5.07$\pm$0.05 & 0.69 & 79.1 \\
 & MoSE~\cite{expertad2026} & 2.64 & 1.49 & 19.32$\pm$0.82 & 0.932$\pm$0.001 & 5.03$\pm$0.04 & 0.86 & \underline{51.9} \\
 & MoD~\cite{raposo2024mod} & 2.86 & 1.33 & \underline{15.96$\pm$1.39} & 0.945$\pm$0.003 & 5.10$\pm$0.05 & 0.94 & -- \\
 & Spat-MoE (Spatial+LB) & 2.69 & 1.49 & 20.56$\pm$1.08$^{***}$ & 0.938$\pm$0.002 & \underline{4.93$\pm$0.03} & 0.66 & 60.1 \\
 & ReflexVLA & 2.81 & 0.58 & 22.33$\pm$0.76$^{***}$ & 0.928$\pm$0.001 & 5.03$\pm$0.01 & \underline{0.36} & -- \\
\rowcolor{OursBg}  & \textbf{SafeRoute-MoE (Ours)} & 2.87 & 1.49 & \drop{17.13$\pm$0.61} & \drop{0.929$\pm$0.006} & \gain{4.85$\pm$0.01} & \drop{0.66} & \gain{31.1} \\
\rowcolor{DeltaBg}  & \textit{$\Delta$ vs.\ Best Baseline} & -- & -- & \drop{+1.17} & \drop{-0.017} & \gain{-0.08} & \drop{+0.30} & \gain{-20.8} \\
\midrule
\textbf{Qwen-Drive} T-L ($d=16$, 234ms) & Dense (Monolithic) & 2.79 & 0.41 & 18.44$\pm$0.76$^{***}$ & 0.935$\pm$0.003 & 4.61$\pm$0.05 & 1.29 & -- \\
 & Std-MoE~\cite{drivemoe2026} & 2.85 & 0.99 & 25.49$\pm$0.53$^{***}$ & 0.873$\pm$0.004 & 4.54$\pm$0.03 & 1.76 & 79.8 \\
 & MoSE~\cite{expertad2026} & 2.64 & 1.48 & 18.08$\pm$0.27$^{***}$ & 0.939$\pm$0.001 & 4.56$\pm$0.03 & \underline{0.50} & 61.8 \\
 & MoD~\cite{raposo2024mod} & 2.86 & 1.30 & \underline{15.94$\pm$0.82}$^{***}$ & 0.940$\pm$0.002 & 4.48$\pm$0.07 & 1.61 & -- \\
 & Spat-MoE (Spatial+LB) & 2.69 & 1.50 & 17.13$\pm$0.40$^{***}$ & \underline{0.942$\pm$0.002} & \underline{4.47$\pm$0.03} & 1.18 & \underline{50.2} \\
 & ReflexVLA & 2.81 & 0.57 & 16.77$\pm$0.12$^{***}$ & 0.932$\pm$0.001 & 4.58$\pm$0.02 & 1.97 & -- \\
\rowcolor{OursBg}  & \textbf{SafeRoute-MoE (Ours)} & 2.87 & 1.51 & \gain{14.03$\pm$0.98} & \drop{0.940$\pm$0.004} & \drop{4.58$\pm$0.01} & \drop{1.34} & \gain{36.5} \\
\rowcolor{DeltaBg}  & \textit{$\Delta$ vs.\ Best Baseline} & -- & -- & \gain{-1.91} & \drop{-0.002} & \drop{+0.11} & \drop{+0.85} & \gain{-13.7} \\
\midrule
\textbf{Qwen-Drive} T-XL ($d=32$, 818ms) & Dense (Monolithic) & 2.79 & 0.41 & 30.52$\pm$0.21 & 0.917$\pm$0.001 & 4.75$\pm$0.01 & 1.67 & -- \\
 & Std-MoE~\cite{drivemoe2026} & 2.85 & 1.00 & 47.82$\pm$2.06$^{***}$ & 0.831$\pm$0.005 & \underline{4.56$\pm$0.02} & \underline{0.69} & 85.3 \\
 & MoSE~\cite{expertad2026} & 2.64 & 1.51 & 30.07$\pm$0.49 & \underline{0.921$\pm$0.003} & 4.65$\pm$0.05 & 1.31 & \underline{16.0} \\
 & MoD~\cite{raposo2024mod} & 2.86 & 1.30 & 31.74$\pm$0.56 & 0.920$\pm$0.002 & 4.71$\pm$0.13 & 1.49 & -- \\
 & Spat-MoE (Spatial+LB) & 2.69 & 1.56 & \underline{29.85$\pm$0.64} & 0.918$\pm$0.004 & 4.69$\pm$0.01 & 1.19 & 50.4 \\
 & ReflexVLA & 2.81 & 0.57 & 33.19$\pm$0.19 & 0.909$\pm$0.001 & 4.88$\pm$0.07 & 1.86 & -- \\
\rowcolor{OursBg}  & \textbf{SafeRoute-MoE (Ours)} & 2.87 & 1.47 & \drop{32.17$\pm$0.32} & \gain{0.930$\pm$0.008} & \drop{4.76$\pm$0.04} & \drop{1.66} & \drop{55.3} \\
\rowcolor{DeltaBg}  & \textit{$\Delta$ vs.\ Best Baseline} & -- & -- & \drop{+2.31} & \gain{+0.009} & \drop{+0.20} & \drop{+0.97} & \drop{+39.3} \\
\midrule
\textbf{AutoVLA} T-S ($d=0$, 47ms) & Dense (Monolithic) & 2.68 & 0.41 & 91.64$\pm$1.82$^{***}$ & 0.602$\pm$0.008 & \underline{5.53$\pm$0.10} & 1.21 & -- \\
 & Std-MoE~\cite{drivemoe2026} & 2.32 & 0.98 & 91.88$\pm$1.14$^{***}$ & 0.608$\pm$0.005 & 5.72$\pm$0.02 & 1.92 & 78.5 \\
 & MoSE~\cite{expertad2026} & 2.53 & 1.47 & 91.09$\pm$2.18$^{***}$ & 0.642$\pm$0.011 & 5.67$\pm$0.04 & 1.49 & \underline{0.9} \\
 & MoD~\cite{raposo2024mod} & 2.74 & 1.27 & 86.66$\pm$6.34$^{***}$ & 0.651$\pm$0.050 & 5.67$\pm$0.07 & 0.78 & -- \\
 & Spat-MoE (Spatial+LB) & 2.58 & 1.46 & 91.68$\pm$1.05$^{***}$ & 0.634$\pm$0.002 & 5.65$\pm$0.10 & \underline{0.56} & 75.5 \\
 & ReflexVLA & 2.57 & 0.57 & \underline{73.74$\pm$0.47} & \underline{0.764$\pm$0.002} & 5.69$\pm$0.05 & 1.34 & -- \\
\rowcolor{OursBg}  & \textbf{SafeRoute-MoE (Ours)} & 2.64 & 1.45 & \gain{71.55$\pm$2.10} & \gain{0.788$\pm$0.003} & \drop{5.96$\pm$0.01} & \drop{0.69} & \drop{75.8} \\
\rowcolor{DeltaBg}  & \textit{$\Delta$ vs.\ Best Baseline} & -- & -- & \gain{-2.19} & \gain{+0.024} & \drop{+0.43} & \drop{+0.13} & \drop{+74.9} \\
\midrule
\textbf{AutoVLA} T-M ($d=8$, 246ms) & Dense (Monolithic) & 2.68 & 0.40 & 80.70$\pm$1.60$^{***}$ & 0.672$\pm$0.005 & \underline{5.53$\pm$0.03} & 1.77 & -- \\
 & Std-MoE~\cite{drivemoe2026} & 2.32 & 1.00 & 90.59$\pm$0.94$^{***}$ & 0.631$\pm$0.003 & 5.66$\pm$0.04 & 1.57 & 60.5 \\
 & MoSE~\cite{expertad2026} & 2.53 & 1.51 & 81.08$\pm$0.91$^{***}$ & 0.720$\pm$0.001 & 5.64$\pm$0.02 & 1.90 & \underline{33.3} \\
 & MoD~\cite{raposo2024mod} & 2.74 & 1.30 & 80.82$\pm$2.12$^{***}$ & 0.728$\pm$0.006 & 5.63$\pm$0.15 & 1.41 & -- \\
 & Spat-MoE (Spatial+LB) & 2.58 & 1.55 & 82.96$\pm$0.94$^{***}$ & 0.720$\pm$0.004 & 5.57$\pm$0.05 & 1.58 & 80.1 \\
 & ReflexVLA & 2.57 & 0.57 & \underline{76.01$\pm$0.54}$^{***}$ & \underline{0.752$\pm$0.004} & 5.63$\pm$0.05 & \underline{1.34} & -- \\
\rowcolor{OursBg}  & \textbf{SafeRoute-MoE (Ours)} & 2.64 & 1.47 & \gain{68.45$\pm$0.59} & \gain{0.795$\pm$0.005} & \drop{5.79$\pm$0.02} & \drop{1.56} & \drop{82.5} \\
\rowcolor{DeltaBg}  & \textit{$\Delta$ vs.\ Best Baseline} & -- & -- & \gain{-7.55} & \gain{+0.043} & \drop{+0.25} & \drop{+0.21} & \drop{+49.2} \\
\midrule
\textbf{AutoVLA} T-L ($d=16$, 255ms) & Dense (Monolithic) & 2.68 & 0.40 & 80.82$\pm$0.73$^{***}$ & 0.685$\pm$0.009 & 5.96$\pm$0.04 & 1.22 & -- \\
 & Std-MoE~\cite{drivemoe2026} & 2.32 & 0.98 & 90.49$\pm$0.82$^{***}$ & 0.610$\pm$0.004 & \underline{5.70$\pm$0.02} & 0.60 & 69.2 \\
 & MoSE~\cite{expertad2026} & 2.53 & 1.46 & 79.51$\pm$0.33$^{***}$ & 0.704$\pm$0.005 & 5.92$\pm$0.05 & 1.80 & \underline{33.3} \\
 & MoD~\cite{raposo2024mod} & 2.74 & 1.27 & 78.53$\pm$0.64$^{**}$ & 0.720$\pm$0.017 & 5.73$\pm$0.02 & 1.90 & -- \\
 & Spat-MoE (Spatial+LB) & 2.58 & 1.46 & 81.01$\pm$0.97$^{***}$ & 0.698$\pm$0.007 & 5.90$\pm$0.02 & 1.51 & 68.9 \\
 & ReflexVLA & 2.57 & 0.57 & \underline{77.01$\pm$1.50} & \underline{0.785$\pm$0.010} & 5.82$\pm$0.06 & \underline{0.25} & -- \\
\rowcolor{OursBg}  & \textbf{SafeRoute-MoE (Ours)} & 2.64 & 1.47 & \gain{75.29$\pm$0.51} & \gain{0.788$\pm$0.014} & \drop{6.06$\pm$0.00} & \drop{0.67} & \drop{78.4} \\
\rowcolor{DeltaBg}  & \textit{$\Delta$ vs.\ Best Baseline} & -- & -- & \gain{-1.72} & \gain{+0.003} & \drop{+0.36} & \drop{+0.42} & \drop{+45.1} \\
\midrule
\textbf{AutoVLA} T-XL ($d=36$, 2188ms) & Dense (Monolithic) & 2.68 & 0.41 & \underline{96.35$\pm$0.10} & 0.616$\pm$0.004 & 5.92$\pm$0.11 & 0.52 & -- \\
 & Std-MoE~\cite{drivemoe2026} & 2.32 & 0.99 & 97.69$\pm$0.27$^{**}$ & 0.591$\pm$0.002 & \underline{5.65$\pm$0.08} & 1.54 & \underline{74.2} \\
 & MoSE~\cite{expertad2026} & 2.53 & 1.47 & 97.09$\pm$0.24 & 0.616$\pm$0.003 & 5.82$\pm$0.07 & 0.57 & 88.9 \\
 & MoD~\cite{raposo2024mod} & 2.74 & 1.27 & 96.55$\pm$0.60 & 0.606$\pm$0.002 & 5.77$\pm$0.04 & 0.94 & -- \\
 & Spat-MoE (Spatial+LB) & 2.58 & 1.47 & 97.38$\pm$0.15 & 0.619$\pm$0.001 & 5.77$\pm$0.04 & 0.68 & 82.2 \\
 & ReflexVLA & 2.57 & 0.57 & 96.64$\pm$0.56 & \underline{0.629$\pm$0.005} & 5.79$\pm$0.05 & \underline{0.37} & -- \\
\rowcolor{OursBg}  & \textbf{SafeRoute-MoE (Ours)} & 2.64 & 1.48 & \drop{96.45$\pm$0.20} & \drop{0.625$\pm$0.003} & \drop{6.05$\pm$0.06} & \drop{1.24} & \drop{83.0} \\
\rowcolor{DeltaBg}  & \textit{$\Delta$ vs.\ Best Baseline} & -- & -- & \drop{+0.10} & \drop{-0.004} & \drop{+0.40} & \drop{+0.86} & \drop{+8.8} \\
\midrule
\textbf{Impromptu-VLA} T-S ($d=0$, 110ms) & Dense (Monolithic) & 2.68 & 0.40 & 55.30$\pm$2.11$^{***}$ & 0.799$\pm$0.006 & 6.03$\pm$0.01 & 0.48 & -- \\
 & Std-MoE~\cite{drivemoe2026} & 2.32 & 0.98 & 86.73$\pm$0.62$^{***}$ & 0.577$\pm$0.001 & 6.48$\pm$0.02 & 1.61 & 74.1 \\
 & MoSE~\cite{expertad2026} & 2.53 & 1.48 & 59.57$\pm$3.97$^{***}$ & 0.811$\pm$0.003 & 6.11$\pm$0.06 & 3.94 & \underline{13.8} \\
 & MoD~\cite{raposo2024mod} & 2.75 & 1.28 & 55.28$\pm$3.12$^{**}$ & \underline{0.824$\pm$0.011} & 6.17$\pm$0.13 & 2.69 & -- \\
 & Spat-MoE (Spatial+LB) & 2.58 & 1.47 & 54.52$\pm$1.54$^{***}$ & 0.817$\pm$0.013 & \underline{5.99$\pm$0.01} & 2.42 & 63.9 \\
 & ReflexVLA & 2.59 & 0.56 & \underline{51.82$\pm$1.43} & 0.820$\pm$0.002 & 6.16$\pm$0.03 & \underline{0.20} & -- \\
\rowcolor{OursBg}  & \textbf{SafeRoute-MoE (Ours)} & 2.65 & 1.45 & \gain{49.34$\pm$1.69} & \gain{0.869$\pm$0.001} & \drop{6.23$\pm$0.07} & \drop{0.45} & \drop{47.7} \\
\rowcolor{DeltaBg}  & \textit{$\Delta$ vs.\ Best Baseline} & -- & -- & \gain{-2.48} & \gain{+0.045} & \drop{+0.24} & \drop{+0.25} & \drop{+34.0} \\
\midrule
\textbf{Impromptu-VLA} T-M ($d=8$, 123ms) & Dense (Monolithic) & 2.68 & 0.41 & 61.38$\pm$2.43$^{***}$ & 0.789$\pm$0.011 & \underline{5.90$\pm$0.07} & 4.50 & -- \\
 & Std-MoE~\cite{drivemoe2026} & 2.32 & 0.98 & 85.28$\pm$0.25$^{***}$ & 0.590$\pm$0.002 & 6.38$\pm$0.01 & \underline{0.48} & 87.4 \\
 & MoSE~\cite{expertad2026} & 2.53 & 1.46 & 60.83$\pm$1.61$^{***}$ & 0.804$\pm$0.006 & 6.07$\pm$0.03 & 3.13 & \underline{0.2} \\
 & MoD~\cite{raposo2024mod} & 2.75 & 1.25 & 50.25$\pm$5.50 & \underline{0.841$\pm$0.016} & 6.23$\pm$0.17 & 0.83 & -- \\
 & Spat-MoE (Spatial+LB) & 2.58 & 1.45 & 53.87$\pm$1.59$^{***}$ & 0.817$\pm$0.003 & 6.11$\pm$0.02 & 2.32 & 48.1 \\
 & ReflexVLA & 2.59 & 0.56 & \underline{47.13$\pm$1.09} & 0.839$\pm$0.003 & 6.13$\pm$0.05 & 1.43 & -- \\
\rowcolor{OursBg}  & \textbf{SafeRoute-MoE (Ours)} & 2.65 & 1.44 & \drop{51.30$\pm$9.38} & \gain{0.873$\pm$0.002} & \drop{6.20$\pm$0.07} & \drop{0.65} & \drop{53.2} \\
\rowcolor{DeltaBg}  & \textit{$\Delta$ vs.\ Best Baseline} & -- & -- & \drop{+4.17} & \gain{+0.033} & \drop{+0.30} & \drop{+0.17} & \drop{+53.0} \\
\midrule
\textbf{Impromptu-VLA} T-L ($d=16$, 124ms) & Dense (Monolithic) & 2.68 & 0.40 & 64.05$\pm$3.81$^{***}$ & 0.768$\pm$0.007 & \underline{5.74$\pm$0.05} & 7.28 & -- \\
 & Std-MoE~\cite{drivemoe2026} & 2.32 & 0.97 & 83.49$\pm$0.10$^{***}$ & 0.585$\pm$0.003 & 6.15$\pm$0.05 & \underline{0.60} & 56.4 \\
 & MoSE~\cite{expertad2026} & 2.53 & 1.48 & 61.31$\pm$3.18$^{***}$ & 0.804$\pm$0.011 & 5.85$\pm$0.03 & 8.56 & \underline{0.0} \\
 & MoD~\cite{raposo2024mod} & 2.75 & 1.25 & \underline{52.01$\pm$3.77}$^{***}$ & 0.839$\pm$0.001 & 5.90$\pm$0.04 & 1.93 & -- \\
 & Spat-MoE (Spatial+LB) & 2.58 & 1.45 & 65.31$\pm$3.84$^{***}$ & 0.806$\pm$0.012 & 5.90$\pm$0.08 & 5.87 & 54.3 \\
 & ReflexVLA & 2.59 & 0.57 & 54.82$\pm$0.46$^{***}$ & \underline{0.847$\pm$0.001} & 6.16$\pm$0.03 & 0.60 & -- \\
\rowcolor{OursBg}  & \textbf{SafeRoute-MoE (Ours)} & 2.65 & 1.44 & \gain{43.20$\pm$1.82} & \gain{0.887$\pm$0.004} & \drop{6.05$\pm$0.03} & \gain{0.51} & \drop{55.1} \\
\rowcolor{DeltaBg}  & \textit{$\Delta$ vs.\ Best Baseline} & -- & -- & \gain{-8.82} & \gain{+0.041} & \drop{+0.31} & \gain{-0.09} & \drop{+55.1} \\
\midrule
\textbf{Impromptu-VLA} T-XL ($d=36$, 7376ms) & Dense (Monolithic) & 2.68 & 0.40 & 94.57$\pm$0.00 & 0.781$\pm$0.005 & 5.77$\pm$0.04 & 4.36 & -- \\
 & Std-MoE~\cite{drivemoe2026} & 2.32 & 0.98 & 94.62$\pm$0.03 & 0.582$\pm$0.000 & 5.94$\pm$0.02 & 2.93 & 83.1 \\
 & MoSE~\cite{expertad2026} & 2.53 & 1.46 & 94.57$\pm$0.00 & 0.792$\pm$0.003 & 5.72$\pm$0.03 & 2.98 & \underline{33.3} \\
 & MoD~\cite{raposo2024mod} & 2.75 & 1.24 & 94.57$\pm$0.00 & 0.805$\pm$0.006 & 5.91$\pm$0.09 & 2.88 & -- \\
 & Spat-MoE (Spatial+LB) & 2.58 & 1.46 & 94.57$\pm$0.00 & 0.798$\pm$0.002 & \underline{5.71$\pm$0.04} & 1.32 & 66.2 \\
 & ReflexVLA & 2.59 & 0.57 & \underline{94.47$\pm$0.03} & \underline{0.813$\pm$0.002} & 6.02$\pm$0.05 & \underline{0.18} & -- \\
\rowcolor{OursBg}  & \textbf{SafeRoute-MoE (Ours)} & 2.65 & 1.44 & \drop{94.50$\pm$0.00} & \gain{0.849$\pm$0.006} & \drop{6.10$\pm$0.07} & \drop{0.35} & \drop{58.7} \\
\rowcolor{DeltaBg}  & \textit{$\Delta$ vs.\ Best Baseline} & -- & -- & \drop{+0.02} & \gain{+0.035} & \drop{+0.39} & \drop{+0.17} & \drop{+25.4} \\
\bottomrule
\end{tabular}%
}
\end{table}

\end{document}